\documentclass[conference]{IEEEtran}
\usepackage{times}
\DeclareRobustCommand{\captiontitle}[1]{{%
  \ifdefined\XeTeXversion\fontfamily{lmr}\fontseries{bx}\selectfont
  \else\bfseries\fi #1}}
\usepackage{amsmath,amssymb,xcolor}
\colorlet{reviewcyan}{black}
\colorlet{reviewblue}{black}

\colorlet{revisionblue}{black}
\newcommand{\romdraft}[1]{\textcolor{revisionblue}{#1}}
\newcommand{\reviewonly}[1]{\textcolor{reviewblue}{#1}}
\newcommand{\examplepanel}[1]{\hyperref[fig:capabilities]{Fig.~\ref*{fig:capabilities}(#1)}}
\usepackage[numbers,sort]{natbib}
\usepackage{graphicx,booktabs,colortbl,tabularx}
\usepackage{placeins}
\usepackage[hidelinks,pdfauthor={Jinu Jeong, Mingyo Seo},pdftitle={Physics Dogma: Fast and High-Fidelity Multiphysics Simulation for Robotic Applications}]{hyperref}

\newcommand{\simname}{Physics Dogma}

\colorlet{tablehighlight}{black!8}
\makeatletter
\newcommand{\tablecaption}[1]{%
  \let\originaltablecaption\@makecaption
  \def\@makecaption##1##2{%
    {\normalfont\footnotesize\raggedright\noindent
      \captiontitle{##1:}~##2\par}%
    \@IEEEtablecaptionsepspace}%
  \caption{#1}%
  \let\@makecaption\originaltablecaption
}
\makeatother

\title{\simname{}: Fast and High-Fidelity Multiphysics Simulation for Robotic Applications}
\author{\reviewonly{Jinu Jeong, Mingyo Seo}
\\\url{https://physics-dogma.github.io}
\thanks{{Correspondence}: {\small {\href{mailto:jinu@jinujeong.com}{\nolinkurl{jinu@jinujeong.com}}}, \href{mailto:mingyo.seo@ucf.edu}{\nolinkurl{mingyo.seo@ucf.edu}}}}
}

\begin{document}
\makeatletter
\IEEEoverridecommandlockouts
\IEEEaftertitletext{%
  \noindent\begin{minipage}{\textwidth}
    \centering
    \includegraphics[width=\linewidth]{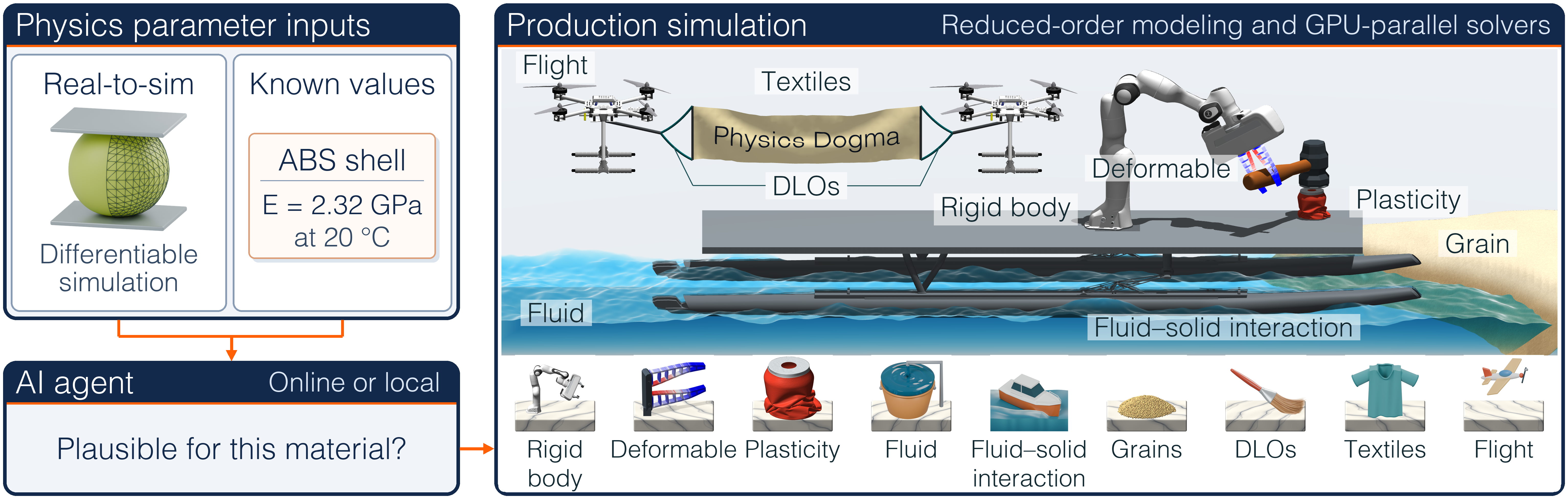}\par
    \def\@captype{figure}%
    \caption{\captiontitle{Overview of \simname{}.} (top left) Users enter known values for material properties or use differentiable simulation to estimate them from measurements.
    (bottom left) An online or local artificial intelligence (AI) agent checks whether these values are plausible for the material.
    (right) With reduced-order models and graphics processing unit (GPU) acceleration, most benchmark simulations ran faster than real time.
    The simulator is based on rigid-body dynamics. Users can readily extend it with models for deformable bodies, plasticity, fluids,
    fluid--structure interaction (FSI), granular materials, deformable linear objects (DLOs), textiles, and aerodynamics to produce physically valid simulations.}
    
    \label{fig:teaser}
  \end{minipage}\vspace{10pt}
}
\makeatother
\maketitle

\begin{abstract}
\textcolor{black}{We developed }a multiphysics simulation framework for robotic applications spanning design, evaluation, planning, and learning.
Simulation enables these activities when physical experiments or representative data are unavailable, but \textcolor{black}{these applications require accurate predictions of} interaction dynamics.
Computational approximations can distort material responses and interaction forces, while detailed physical models remain costly.
We present \textbf{\simname{}},  \textcolor{black}{a physics engine that} couples \textcolor{black}{deformable robots with different objects and environments}.
The framework supports deformable solids, shells, liquids, granular media, and environmental loads.
Reduced-order models, parallel computation on graphics processors, and contact-triggered solves reduce computational cost, while differentiable \textcolor{revisionblue}{simulation} fits physical parameters to measurements.
Physics simulation ran faster than real time on average in \textcolor{black}{14 of 16} \textcolor{black}{representative} task types on a single workstation, excluding rendering.
We evaluated the framework in Franka Emika Panda robot scenarios and validated its physical responses through four experimental comparisons and four theoretical benchmarks.
\end{abstract}

\section{Introduction}
Simulation lets engineers design and train robots before they can build them or collect data where they will operate. Engineers can run trials to evaluate controllers~\citep{tunyasuvunakool2020dmcontrol}, optimize hardware~\citep{ha2018computational}, plan motion, and generate learning data~\citep{mandlekar2023mimicgen}. The effectiveness of these applications depends on the simulator's ability to faithfully and efficiently reproduce the physical interactions between robots and their environments. However, achieving this capability presents three fundamental challenges.

\begin{enumerate}
\item Computational cost of high-fidelity models
\item Coupling high-fidelity models across physical domains
\item Parameter extraction for physics models
\end{enumerate}

First, closed-form solutions are rarely available for objects with complex geometries. Numerical approaches typically discretize the object's geometry into small pieces called mesh elements, where finer discretization improves spatial resolution at the expense of increased computational cost~\citep{goury2018fast}.

Second, robots and manipulated objects exhibit coupled physical dynamics. Simulating such interactions is challenging because the motion and forces of each system depend on those of the other. For example, Fig.~\ref{fig:teaser} (right) shows deformable fingers gripping a hammer. Striking an aluminum can with the hammer can \textcolor{black}{leave a permanent dent and transmit reaction forces to the gripper}.
Predicting both the permanent deformation and the resulting load on the robot requires capturing how the deformation of the can and the contact forces affect each other~\citep{cancrush2024}. 

\begin{table*}[!t]
\centering
\tablecaption{\captiontitle{Physics models and material parameter estimation in representative simulators.}
\textcolor{black}{The comparison includes documented extensions. In the material fitting row, \textit{Unverified} indicates that the reviewed sources do not specify a fitting method.}
\textcolor{black}{The table uses abbreviations for rigid-body dynamics (RBD), finite element method (FEM), component mode synthesis (CMS), proper orthogonal decomposition (POD), material point method (MPM), position-based dynamics (PBD), smoothed particle hydrodynamics (SPH), lattice Boltzmann method (LBM), Drucker--Prager (DP), discrete element method (DEM), soft-sphere discrete element method (SSDEM), discrete elastic rods (DER), one-dimensional (1D), and Markov chain Monte Carlo (MCMC).}
\textcolor{black}{FSI entries give representative documented interactions. MuJoCo and Drake apply modeled loads for a specified ambient flow. $^{*}$Genesis documents SPH--FEM contact as experimental. In \simname{}, the liquid and rigid cup exchange motion and loads, while the flexible wing exchanges shape and loads with an unsteady vortex-lattice model (Appendices~\ref{si:materials} and~\ref{si:coupling}).}}
\label{tab:simulators}

\footnotesize
\setlength{\tabcolsep}{2pt}
\renewcommand{\arraystretch}{1.08}
\resizebox{\textwidth}{!}{%
\begin{tabular}{@{}l*{6}{l}>{\columncolor{tablehighlight}[\tabcolsep][0pt]}l@{}}
\toprule
 & \multicolumn{6}{c}{Existing simulators} & \multicolumn{1}{l@{}}{} \\
\cmidrule(lr){2-7}
Physics & MuJoCo & Isaac Sim/PhysX & Genesis & Drake & SOFA & Project Chrono & \captiontitle{\simname{} (ours)} \\
 & \citep{mujoco_physics_docs}\,\citep{mujoco_cable_docs}
 & \citep{omniphysics_docs}\,\citep{physx_surface_docs}
 & \citep{genesis_extended_docs}\,\citep{genesis_physics_docs}
 & \citep{han2023convex}\,\citep{drake_physics_docs}
 & \citep{faure2012sofa}\,\citep{sofa_physics_docs,sofa_surface_beam_docs,sofa_sph}
 & \citep{chrono_extended_docs}\,\citep{chrono_physics_docs} & \\
\midrule
Rigid bodies   & \textbf{RBD} & \textbf{RBD} & \textbf{RBD} & \textbf{RBD} & \textbf{Rigid dynamics} & \textbf{RBD} & \textbf{RBD} \\
Elastic solids & \textbf{FEM} & \textbf{FEM} & \textbf{FEM}; MPM; PBD & \textbf{FEM} & \textbf{FEM} & \textbf{FEM} & \textbf{FEM} (CMS, POD) \\
Plasticity     & -- & -- & MPM solids & -- & \textbf{FEM} solids & \textbf{FEM} solids & \textbf{\boldmath$J_2$ shell FEM} \\
Fluid dynamics & -- & PBD & SPH; MPM; PBD & -- & SPH plugin & SPH & Free-surface LBM \\
\textcolor{revisionblue}{FSI} & \textcolor{revisionblue}{\shortstack[l]{Modeled fluid\\loads~\citep{mujoco_fsi_loads}}} & \textcolor{revisionblue}{\shortstack[l]{PBD fluid--\\rigid body~\citep{physx_pbf_demo}}} & \textcolor{revisionblue}{\shortstack[l]{SPH--rigid\\SPH--FEM$^{*}$~\citep{genesis_fsi_pairs}}} & \textcolor{revisionblue}{\shortstack[l]{Wing force\\model~\citep{drake_wing_loads}}} & \textcolor{revisionblue}{\shortstack[l]{SPH--mesh\\plugin~\citep{sofa_sph}}} & \textcolor{revisionblue}{\shortstack[l]{SPH--rigid\\or flexible~\citep{chrono_extended_docs}}} & \textcolor{revisionblue}{\shortstack[l]{LBM--rigid cup\\Air--flexible wing}} \\
Granular media & -- & PBD & DP MPM & -- & -- & \textbf{DEM}; SPH continuum & DP MPM; \textbf{SSDEM} \\
DLOs (rods/fibers) & Elastic cable plugin & -- & PBD ropes & -- & Beam \textbf{FEM} & Beam/cable \textbf{FEM} & DER \\
Textiles (cloth/sheets) & \textbf{FEM} & \textbf{FEM} & \textbf{FEM}; PBD & -- & \textbf{FEM} & \textbf{FEM} & \textbf{FEM} \\
Material fitting method & 1D search~\citep{chen2025rodid} & Unverified & \shortstack[l]{Reverse-mode autodiff\\(DLO-Lab ropes)~\citep{cao2026dlolab}} & Unverified & Unscented Kalman filter~\citep{sofaoptimus} & Bayesian MCMC~\citep{hu2024soilfit} & Forward sensitivity method \\
\bottomrule
\end{tabular}%
}\par\smallskip
\end{table*}

Third, physics models maintain their general applicability by separating the form of the governing equations from material-specific parameters, such as elastic moduli, density, and viscosity. However, accurately simulating a particular physical system requires knowledge of these parameters, which can be difficult to determine under unfamiliar or extreme operating conditions, such as those in the deep sea or in space~\citep{teos10density,sullivan2011regolith}.

\begin{table*}[t]
\centering
\tablecaption{\captiontitle{Motion and load exchange in \simname{}.} \textcolor{black}{Each row lists the motion or flow supplied to a model and the response it computes.}}
\label{tab:models}
\small
\setlength{\tabcolsep}{4pt}
\begin{tabularx}{\textwidth}
{@{}l >{\raggedright\arraybackslash}X >{\raggedright\arraybackslash}X@{}}
\toprule
Interaction Objects & Inputs & Outputs \\
\midrule
Compliant grasp or handover & Gripper motion at the contact surface & Contact forces on each gripper holding the object \\
Ball and paddle & Paddle motion during impact & Shell contact impulse on the paddle \\
Liquid and container & Rigid wall motion & Fluid force and torque on the container \\
Grains and container (SSDEM) & Prescribed wrist rotation & Grain trajectories and discharge history \\
Flexible wing and air & Wing shape and velocity & Distributed aerodynamic loads on the wing \\
Hair and clamp & Motion of the fiber roots & Root forces and moments on the clamp \\
Cloth and gripper & Finger motion at cloth contacts & Contact forces in the joint cloth and robot solve \\
Marine propulsion & Shaft speed and local inflow & Propeller thrust on the vehicle \\
\bottomrule
\end{tabularx}
\end{table*}

We argue that real-time, high-fidelity simulation is achievable even in environments unfamiliar to the robot through the integration of model reduction, GPU acceleration, and differentiable simulation. Our approach integrates techniques developed largely independently within and beyond the robotics community, drawing on established numerical methods from industrial simulation, such as finite element analysis for deformable solids. We further employ an AI agent to guide the estimation of material parameters from measurements through differentiable simulation.

\section{Related Work}
\subsection{Robotics and Multiphysics Simulation}
MuJoCo models articulated robots and contact~\citep{mujoco_physics_docs}.
\reviewonly{It also supports elastic flex elements and phenomenological fluid forces~\citep{todorov2012mujoco,mujoco_physics_docs}. Isaac Sim uses PhysX finite elements for deformable solids and position-based particles for liquids and grains. Genesis integrates rigid-body, FEM, MPM, PBD, and SPH solvers~\citep{genesis2024,genesis_physics_docs}.} SOFA couples different mechanical models~\citep{faure2012sofa}, and Drake models frictional contact between rigid and deformable bodies~\citep{han2023convex}.
\reviewonly{Project Chrono also couples mechanical systems~\citep{tasora2016chrono}. At the task level, Isaac Lab~\citep{mittal2025isaaclab} and ManiSkill~\citep{tao2025maniskill3} support robot evaluation, while SoftGym uses FleX to benchmark manipulation of deformable objects and liquids~\citep{lin2020softgym}.} \textcolor{revisionblue}{These tools let researchers test robot policies in tasks involving deformable objects and liquids.}
\textcolor{black}{However,} \textcolor{revisionblue}{existing robot simulators differ in which phenomena they model at high fidelity and which of those models they can couple.}
\hyperref[tab:simulators]{Table~\ref*{tab:simulators}} compares material models and fitting methods.
\textcolor{revisionblue}{Inaccurate modeling of these phenomena can compromise the reliability of multiphysics predictions.}
\textcolor{revisionblue}{Physics Dogma combines high-fidelity models of individual physical phenomena with two-way coupling at their shared interfaces. Each model solves its governing equations and exchanges motion and loads with neighboring models to advance the coupled system.}

\begin{figure*}[t]
\centering
\includegraphics[width=.84\textwidth]{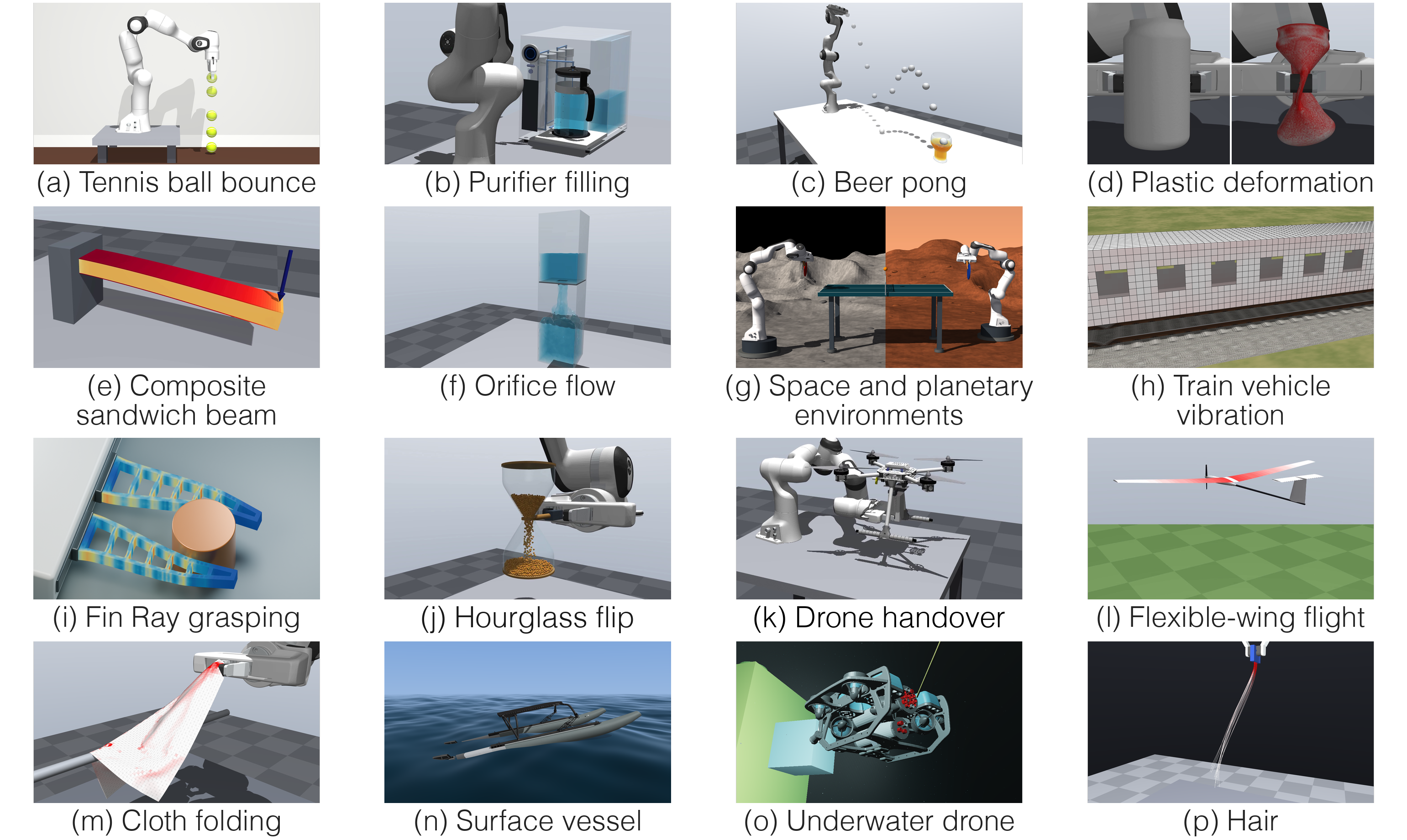}
\caption{\captiontitle{Representative simulations in \simname{}.} Panel (a) shows a 0.45\,m drop. Panel (i) shows the final cylinder grasp.
Static beam deflection in (e) is magnified $20\times$. In (h), elastic deformation
and rigid-body motion are magnified $\textcolor{black}{10{,}000}\times$ and $300\times$,
respectively. Panel (d) shows first contact and peak compression, from left to right. Panel (g) shows the ball crossing the net in the Moon--Mars rally. In (j), the Panda flips an hourglass holding 3,468 spherical grains.}\label{fig:capabilities}
\end{figure*}

\subsection{Model Reduction and Numerical Simulation}
Model reduction accelerates soft-robot simulation and control~\citep{goury2018fast}.
\reviewonly{Projection onto a low-dimensional basis also reduces the cost of deformable-body simulation and joint optimization of robot design and control~\citep{benner2015survey,kim2009skipping,schaff2023crawlers}.} The retained modes must capture deformation under task loads.
\textcolor{revisionblue}{\textcolor{black}{The Neural Deformable Optimizer (NeDO)} accelerates deformable-body simulation on the full mesh~\citep{zhou2026nedo}. At each solver iteration, it uses energy gradients and previous updates to predict how far each vertex should move.}

Existing robot simulators can be too slow for repeated multiphysics trials or lose physical accuracy when accelerated. A faster solver alone does not establish how accurately a coupled simulation predicts forces and motion. Faster solvers enable real-time evaluation of robot actions prior to execution. Physics Dogma uses model reduction and GPU acceleration to increase simulation speed while preserving accuracy in task-relevant quantities. For example, despite the nonlinear deformation and contact challenges in a Fin Ray grasp, model reduction achieved faster-than-real-time simulation. GPU acceleration also enabled real-time simulation of fluids, FSI, and granular dynamics.

\subsection{World Models and Environmental Variation}
\textcolor{revisionblue}{World models can learn physical behavior from observations without requiring an explicit, accurate model of the underlying physics. Their predictions depend on the experience available during training, so accurate physical responses under unobserved conditions are not guaranteed~\citep{hafner2025worldmodels}.}
\textcolor{revisionblue}{One way to cope with uncertainty in the simulated dynamics is domain randomization. Varying physical parameters during training can help policies transfer to real robots~\citep{peng2018sim}, but successful transfer does not guarantee accurate physical predictions.} Genesis demonstrated FSI by simulating water droplets flowing down a beer bottle without penetrating the glass in its publicly released demonstration video~\citep{zhou2024genesisdemo}. However, when simulating gravity-driven droplet motion along a solid surface, the simulation may not have adequately captured the viscous frictional forces at the fluid--solid interface, potentially leading to predominantly translational motion of the droplets.
\textcolor{revisionblue}{\textcolor{revisionblue}{Physics Dogma uses} governing equations and physical parameters to predict responses under new conditions without retraining. When these parameters describe properties shared across conditions, values identified from limited observations can support predictions across a range of unobserved conditions within the validity of the governing equations.}

\subsection[Agent-Guided Modeling and Differentiable Simulation]{Agent-Guided Modeling and Differentiable \textcolor{revisionblue}{Simulation}}
\textcolor{revisionblue}{The accuracy of a physics simulation depends on its parameter values, motivating researchers to develop methods for estimating these parameters from observations of real systems.}
In the RoboSimStudio wiping task~\citep{chen2026robosimstudio}, agents refined a simulation using hardware feedback.
\reviewonly{They built the simulation from video} \textcolor{revisionblue}{and corrected a support constraint after testing the policy on hardware. The support moved during wiping but had been fixed in simulation.}
DiffPD computes derivatives with respect to material properties~\citep{du2022diffpd}. \textcolor{revisionblue}{These derivatives guide parameter updates that reduce the discrepancy between simulated and measured responses.}

\textcolor{revisionblue}{Identifying individual properties requires measurements that distinguish their effects.} \textcolor{revisionblue}{When different parameter values yield the same task outcome, an agent cannot infer those values from task success alone. Differentiable simulation can fit parameters to measurements, but selecting informative measurements and checking the physical plausibility of the fit remain separate steps.}
\textcolor{revisionblue}{AI agents and differentiable simulation play complementary roles in estimating material parameters from limited observations. Differentiable simulation supplies gradients to fit the parameters used to predict responses under new loads. The agent selects measurements and checks the fitted values for physical plausibility.}

\section{Method}
\begin{figure*}[t]
\centering
\includegraphics[width=\textwidth]{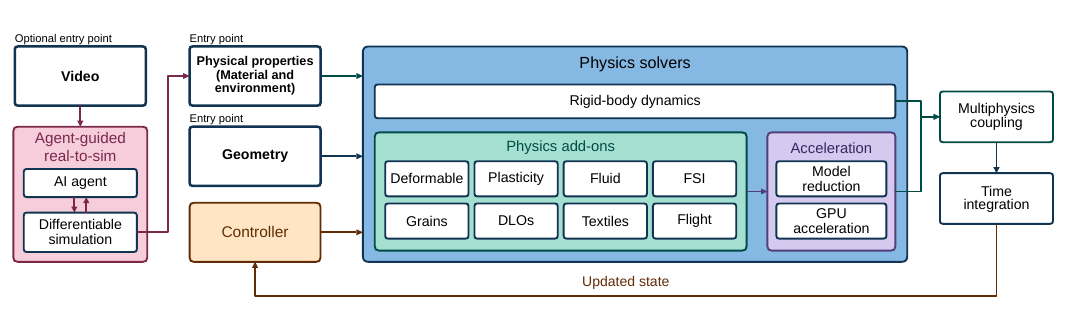}
\caption{\captiontitle{Software architecture of \simname{}.} Physics Dogma provides two primary entry points: physical properties and geometry, each of which can be varied independently across simulations. When material properties are unknown, users can optionally provide video observations to estimate them through agent-guided differentiable simulation. Rigid-body dynamics and physics add-ons are integrated through multiphysics coupling, while model reduction and GPU acceleration improve computational efficiency. Following time integration, the updated state is fed back to the controller, closing the simulation loop.}
\label{fig:method-overview}
\end{figure*}
\simname{} is a modular physics engine that extends rigid-body dynamics with high-fidelity physics add-ons (Fig.~\ref{fig:method-overview}).
Users specify the geometry of robots and objects, material properties, and environmental conditions.
When a material property is unknown, an AI agent guides differentiable simulation to estimate it from video observations.

The engine solves the governing equations of the selected physics models.
Reduced-order models and GPU parallelization accelerate the calculations.
\simname{} couples a robot to objects or its environment by exchanging motion and forces at their shared boundaries.
Time integration advances the coupled system, and the robot controller receives the updated state for closed-loop simulation.

\subsection[High-Fidelity Physics Models]{High-Fidelity Physics Models}\label{sec:physical-models}
Joint torques drive the robot\textcolor{revisionblue}{, and friction} \reviewonly{at the fingers determines how the grasped object moves.} For a solid with nodal displacements $u$ and material parameters $\theta$,
\begin{equation}
 M\ddot u+C\dot u+f_{\mathrm{int}}(u;\theta)=f_{\mathrm{ext}}+\textcolor{revisionblue}{f_{\mathrm{intf}}} .
 \label{eq:solid}
\end{equation}
$M$ and $C$ are the mass and damping matrices. $f_{\mathrm{int}}$ denotes internal forces. $f_{\mathrm{ext}}$ includes gravity and prescribed loads such as ambient pressure. \textcolor{revisionblue}{$f_{\mathrm{intf}}$ accounts for loads exchanged with other models, including contact forces and fluid loads (Appendix~\ref{si:balances}).} Elastic fingers recover on unloading, while plastic shells retain folds.
\reviewonly{For a sealed shell, the pressure difference across the wall also contributes to its load.}

Free-surface LBM tracks water~\citep{korner2005lattice}.
\reviewonly{A moving wall displaces water, and the resulting momentum exchange gives the load on the container.} Frictional MPM models sand piling and flowing under shear~\citep{klar2016drucker}.
\reviewonly{For discrete grains, SSDEM advances each sphere under gravity and frictional contact, accounting for both translation and spin.}

Rods model hair \textcolor{revisionblue}{fibers that} \reviewonly{stretch, bend, twist, and rub against one another.} Cloth stretches, bends, and contacts itself.
\reviewonly{Stretching stiffness depends on material direction\textcolor{revisionblue}{, while bending} stiffness is specified independently.} Propulsion and fluid loads drive marine vehicles\textcolor{revisionblue}{, which} \reviewonly{use precomputed hydrodynamic coefficients. Waves excite the surface vessel, while current and tether tension load the underwater vehicle.}
\textcolor{revisionblue}{Aerodynamic models provide loads on drones and flexible wings (Appendix~\ref{si:materials}). We use nonlinear elasticity to model large deformations of the Fin Ray fingers (Appendix~\ref{si:finray-grasp}) and an elastoplastic shell model to simulate can buckling (Appendix~\ref{si:materials}).}

\subsection{Coupling and Environmental Variation}\label{sec:model-coupling}
\textcolor{revisionblue}{\simname{} couples models through motion and loads at shared boundaries and uses environmental conditions to determine external loads and material properties.}
Table~\ref{tab:models} lists interface motions and loads. Within each 1\,ms grasp step, the solver updates contact until the force mismatch falls below 0.1\% of \textcolor{black}{the} target grip force. Water loads the moving cup. In the SSDEM example, the rotating hourglass walls drive the grains.
\reviewonly{Both solvers currently require a rigid container boundary.} The immersed ball experiences buoyancy, drag, added mass, and wave damping. Gravity sets body forces, gas density affects drag, and ambient pressure loads a sealed shell.
\reviewonly{Gas viscosity also affects the aerodynamic loads. Temperature changes both shell stiffness and the pressure of the enclosed gas. Appendices~\ref{si:materials}--\ref{si:balances} detail these models and their coupling.}

\subsection{Computational Acceleration}
\textcolor{revisionblue}{Physics Dogma uses reduced-order models (ROMs) to accelerate structural simulations.}
Modes $B$ with amplitudes $z$ reduce the degrees of freedom via $u\approx Bz$. Projecting Eq.~(\ref{eq:solid}) gives
\begin{equation}
 M_r\ddot z+C_r\dot z+B^\top f_{\mathrm{int}}(Bz;\theta)=B^\top(f_{\mathrm{ext}}+\textcolor{revisionblue}{f_{\mathrm{intf}}}).
\end{equation}
Here $M_r=B^\top MB$ and $C_r=B^\top CB$. \textcolor{revisionblue}{This projection applies to deformable solids modeled as 3D continua, shells in 3D space, 2D planar solids, or 1D beams and rods.} We compute contact on the reconstructed surface. \textcolor{revisionblue}{For example, we combine \textcolor{black}{CMS}~\citep{craig1968coupling} with \textcolor{black}{POD}~\citep{sirovich1987turbulence} to reduce the nonlinear Fin Ray finger model.} Weighted integration accelerates internal force calculations~\citep{an2008cubature}. \textcolor{revisionblue}{Appendix~\ref{si:reduction} details the construction of the reduced bases.}

\textcolor{revisionblue}{We implemented parallel GPU solvers for fluids, particles, and shells. In the low-Mach limit, LBM recovers the Navier--Stokes equations that conventional finite-volume solvers discretize directly. Soft-sphere DEM computes particle contact forces, and the shell solver updates stresses using plane-stress $J_2$ plasticity (Appendix~\ref{si:materials}).}

\subsection[Agent-Guided Real-to-Sim]{\textcolor{revisionblue}{Agent-Guided Real-to-Sim}}
\textcolor{revisionblue}{
To obtain the material parameters required for physics simulation, we use an AI agent to run differentiable simulations. The agent selects informative observables from the available measurements and proposes initial values for the parameters to be optimized. The differentiable simulator computes the sensitivity of each observable to the material parameters~\citep{jeong2026diffgle}. A least-squares solver uses these sensitivities to minimize the error between simulated and measured responses. The agent checks the physical plausibility of the fitted values, and we test predictions against held-out measurements (Appendix~\ref{si:sensitivities}).}

\section{Examples}
\textcolor{revisionblue}{To showcase our simulator's ability to predict robot interactions with different materials and environments, we provide examples in manipulation, transport, and locomotion (Fig.~\ref{fig:capabilities}).} Cylinder grasping tests finger elasticity, and can crushing tests permanent deformation. Filling a pitcher and flipping an hourglass test liquid and granular flow. Ball returns test flight under different gravities.
\reviewonly{We \textcolor{black}{prescribed} finger displacements for cylinder grasping and can compression, and wrist rotation for the hourglass.} We evaluated accuracy and speed. The real-time factor (RTF) is simulated time divided by wall time.
\reviewonly{We timed physics, control, and load exchange, excluding model construction, rendering, and logging.}

\begin{table}[b]
\centering
\tablecaption{\captiontitle{Space ping-pong \textcolor{black}{RTF}.} Average RTF ranged from 2.15 in orbit to 6.99 on the Moon. Higher RTF values indicate faster simulation. An RTF of 1 corresponds to real time.}
\label{tab:space}
\begin{tabular*}{\columnwidth}{@{\extracolsep{\fill}}lrrrr@{}}
\toprule
 & Earth & Mars & Moon & Orbit \\
\midrule
Avg. RTF & \textbf{3.72} & \textbf{4.65} & \textbf{6.99} & \textbf{2.15} \\
\bottomrule
\end{tabular*}
\end{table}

\subsection[Tennis-Ball Compression and Elastic Impact]{\reviewonly{Tennis-Ball Compression and Elastic Impact}}
The Panda \textcolor{black}{squeezed} a gas-filled tennis ball and \textcolor{black}{dropped} it onto a rigid floor to predict the contact force during grasp and impact (\examplepanel{a}).
\reviewonly{We \textcolor{black}{projected} the shell's \textcolor{black}{27,783} degrees of freedom \textcolor{black}{(DOF)} onto 46 coordinates learned from impact snapshots.}
The reduced model reproduced the full model's peak impact force within 1.3\% at 1.66 times real time, and reduction cut runtime from about 190 to 2.92\,s (65.5-fold) in a separate 4.96\,s grasp-and-drop task (Appendix~\ref{si:film-runs}).
\reviewonly{The impact basis was 3.5 times too stiff during the initial squeeze, so predicting grip force as well as impact force requires compression snapshots.}

\subsection[Free-Surface Filling]{\reviewonly{Free-Surface Filling}}
The robot \textcolor{black}{pressed} a dispenser button to fill a pitcher, and we \textcolor{black}{predicted} when the water \textcolor{black}{arrived} and how its level \textcolor{black}{rose} (\examplepanel{b}).
\reviewonly{A force above 5\,N for 10\,ms \textcolor{black}{started} the pump, and an analytic falling stream \textcolor{black}{carried} the prescribed flux between two free-surface LBM domains with 3 and 5\,mm grids.}
\reviewonly{At 327.6\,s after the water first reached the pitcher, the predicted volume was \textcolor{black}{1,683}\,ml.}
\reviewonly{The level history gives the time needed to reach a target fill level for the specified inflow and gas pressure.}

\subsection[Solid Rebound and Liquid Entry]{\reviewonly{Solid Rebound and Liquid Entry}}
A ping-pong ball \textcolor{black}{bounced} off a table into a goblet in \examplepanel{c}, where we \textcolor{black}{tracked} when it \textcolor{black}{entered} the water and how it \textcolor{black}{moved} after entry.
\reviewonly{The shell model \textcolor{black}{set} the table rebound, and the ball then \textcolor{black}{moved} the LBM boundary and \textcolor{black}{experienced} a force that \textcolor{black}{depended} on its immersion below the local surface.}
The full throw ran at 2.15 times real time, including a liquid phase that ran at 1.27 times real time.
\reviewonly{The predicted trajectory connects the table rebound to the instant of entry, so both events can be timed against the same recording.}

\subsection[Plasticity and Shell Buckling]{\reviewonly{Plasticity and Shell Buckling}}
Two fingers \textcolor{black}{compressed} an aluminum can in \examplepanel{d} to predict where the wall \textcolor{black}{buckled} and how the folds \textcolor{black}{carried} load.
\reviewonly{As each finger \textcolor{black}{moved} 31.72\,mm at up to 20\,mm/s, the GPU shell FEM \textcolor{black}{computed} membrane forces, bending, and $J_2$ plasticity.}
The can buckled at about 140\,N per finger in a 1.664\,s motion that took 15.45\,s to compute, and a separate force-limited grasp produced a dent at 70\,N.
\reviewonly{The video locates the folds, while the computed stress field shows where stress concentrates along them (\hyperref[si:can-stress]{Appendix~\ref*{si:materials}}).}

\begin{table*}[t]
\centering
\tablecaption{\captiontitle{Simulation speed by task.} On average, 14 of 16 task types ran faster than real time. Higher RTF values indicate faster simulation. An RTF of 1 corresponds to real time. \textcolor{black}{Min. gives the lowest phase-average RTF. Late reports the percentage of missed step deadlines.}}
\label{tab:performance}
\small
\setlength{\tabcolsep}{3pt}
\renewcommand{\arraystretch}{1.08}
\begin{tabular*}{\textwidth}{@{\extracolsep{\fill}}lrrr@{\hspace{1.8em}}lrrr@{}}
\toprule
Example & Avg. RTF & Min. & Late (\%) & Example & Avg. RTF & Min. & Late (\%) \\
\cmidrule(r){1-4}\cmidrule(l){5-8}
(a) Elastic impact & \textbf{1.66} & 1.59 & 1.4 &
(i) Fin Ray cylinder grasp & \textbf{2.33} & \textemdash{} & \textemdash{} \\
(b) Purifier filling & \textbf{1.13} & 0.91 & 35 &
(j) Hourglass flip & \textbf{3.05} & 2.89 & 0 \\
(c) Ball entry, liquid phase & \textbf{1.27} & 1.21 & 0.8 &
(k) Drone \textcolor{black}{handover} & \textbf{1.70} & 0.95 & 2.3 \\
(d) Can, 1.664\,s finger motion & 0.108 & \textemdash{} & \textemdash{} &
(l) Flexible-wing flight & \textbf{4.1} & 3.98 & 0 \\
(e) Beam release, 64 modes & \textbf{9.32} & \textemdash{} & \textemdash{} &
(m) Cloth folding & 0.0141 & \textemdash{} & \textemdash{} \\
(f) Orifice flow, 5\,mm & \textbf{1.17} & \textemdash{} & \textemdash{} &
(n) Surface vessel & \textbf{23.7} & \textemdash{} & \textemdash{} \\
(g) Ball task (Table~\ref{tab:space}) & \textbf{2.15\textendash{}6.99} & \textemdash{} & \textemdash{} &
(o) Underwater drone & \textbf{7.60} & \textemdash{} & \textemdash{} \\
(h) Train vibration & \textbf{3.90} & \textemdash{} & \textemdash{} &
(p) Hair & \textbf{1.21} & \textemdash{} & \textemdash{} \\
\bottomrule
\end{tabular*}
\end{table*}

\begin{figure*}[t]
\centering
\includegraphics[width=\textwidth]{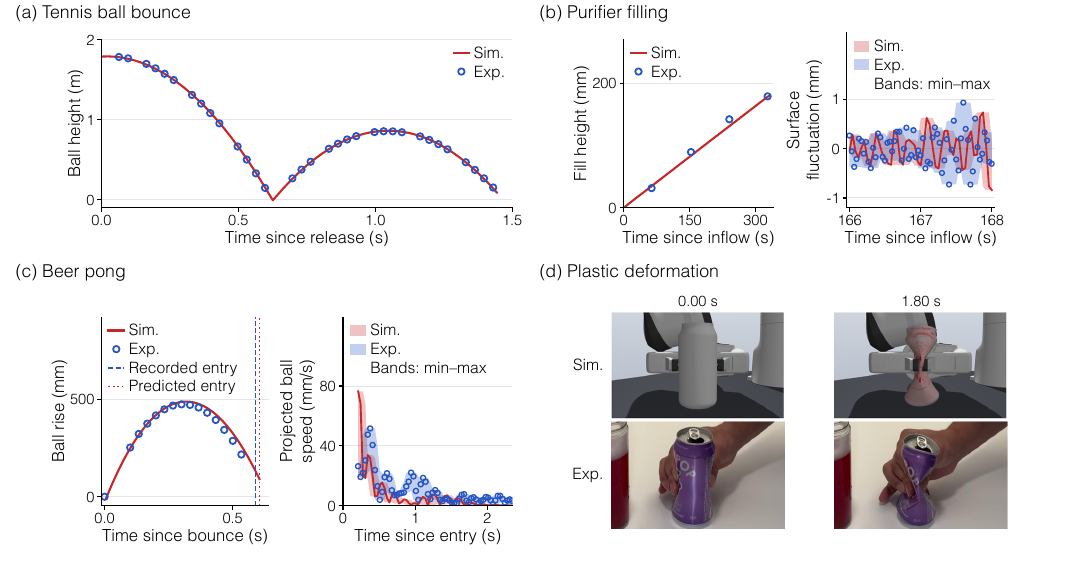}
\caption{\captiontitle{Experimental validation.} Solid red lines show simulations. Open blue circles mark measurements. (a) Tennis ball bounce. The ball was released from 1.8\,m at 0\,s.
(b) Pitcher fill height and local surface fluctuations.
(c) Ball rise and post-entry projected speed. \textcolor{black}{We withheld the seven descending positions from the fit.}
In the left plot, the dashed and dotted lines mark recorded and predicted entry, respectively.
For surface fluctuation and ball speed, shading spans the local minimum and maximum within $\pm0.10$\,s for experiment (blue) and simulation (red), showing how much each signal varies over that short interval. (d) Plastic deformation. Simulated finger loading and recorded hand loading are shown at 0 and 1.80\,s from the start of each compression sequence. }
\label{fig:validation}
\end{figure*}

\subsection[Composite Sandwich Beam]{\reviewonly{Composite Sandwich Beam}}
We \textcolor{black}{loaded} the free end of each sandwich beam in \examplepanel{e} with 100\,N to predict how tip deflection \textcolor{black}{changed} with span~\citep{allen1969sandwich}.
\reviewonly{Linear static H20 elements \textcolor{black}{resolved} bending in the two 1\,mm aluminum faces and shear in the 20\,mm foam core under a uniform end traction.}
\reviewonly{At a fixed width of 50\,mm, the finest meshes gave tip deflections of 0.488, 1.245, and 6.514\,mm for spans of 150, 250, and 500\,mm.}
\reviewonly{Core shear dominates in the short beam and face bending in the long beam. Releasing the 100\,N load from the 250\,mm beam excites free vibration. A 64-mode model ran at 9.32 times real time and reproduced the full-FEM tip displacement and core shear stress with relative root-mean-square (RMS) errors of 0.117\% and 5.29\%, respectively, over 1\,s.}

\subsection[Gravity-Driven Drainage (Orifice Flow)]{\reviewonly{Gravity-Driven Drainage (Orifice Flow)}}
We \textcolor{black}{drained} the tank in \examplepanel{f} to predict how the outlet jet \textcolor{black}{slowed} as the water level \textcolor{black}{fell}.
\reviewonly{Gravity \textcolor{black}{drove} water from a $160\times160$\,mm tank through a $40\times40$\,mm floor orifice into a catch tank, with no prescribed flux.}
\reviewonly{As the level fell from 250 to 40\,mm, the 5\,mm grid resolved the falling jet at 1.17 times real time.}
\reviewonly{The level and jet histories allow separate checks of how fast water leaves the tank and how fast the jet travels after leaving it.}

\subsection[Space Environments]{\reviewonly{Space Environments}}\label{sec:review-space}
We \textcolor{black}{simulated} paddle returns on Earth, Mars, and the Moon to predict the time available for the next stroke (\examplepanel{g} shows a Moon--Mars rally).
\reviewonly{The three planetary runs \textcolor{black}{used} a fixed robot base and a common target height, while in orbit the robot \textcolor{black}{returned} the ball against a wall and its base \textcolor{black}{recoiled} (Table~\ref{tab:space_details}).}
At a target rise of 0.30\,m, the mean intervals were 0.500\,s on Earth, 0.804\,s on Mars, and 1.217\,s on the Moon.
\reviewonly{All four configurations ran faster than real time (Table~\ref{tab:space}), allowing repeated trials with the paddle timing appropriate to each environment.}

\subsection[Train Vehicle Vibration]{\reviewonly{Train Vehicle Vibration}}
We \textcolor{black}{ran} a train across dipped rail joints at 64 speeds to find which speeds \textcolor{black}{excited} the largest car-body bending response (\examplepanel{h}).
\reviewonly{Joints spaced 25\,m apart \textcolor{black}{excited} the body through the bogies and suspension, and three bending modes and two static correction vectors \textcolor{black}{represented} the elastic response alongside rigid bounce and pitch.}
\reviewonly{The largest mid-car bending amplitude in the sweep was 15.2\,$\mu$m at 20.409\,m/s.}
\reviewonly{The five-coordinate model allows rapid speed sweeps for the assumed car-body and suspension properties.}

\subsection[Fin Ray Cylinder Grasp]{\reviewonly{Fin Ray Cylinder Grasp}}
We \textcolor{black}{closed} a Fin Ray gripper around a cylinder to predict grip force as the fingers \textcolor{black}{deformed} (\examplepanel{i}).
\reviewonly{The reduced model \textcolor{black}{used} 26 coordinates and 400 integration points and \textcolor{black}{evaluated} contact on the reconstructed finger surface.}
The 1\,s dynamic grasp took 0.429\,s on one core with 1\,ms steps, and a separate quasi-static test at a held-out cylinder position gave a final force within 0.53\% of full nonlinear FEM and a maximum nodal error of 0.077\,mm.
\reviewonly{At 2.33 times real time, the dynamic model permits repeated closure trials, with the quasi-static force comparison providing a check at a position outside the training set (Appendix~\ref{si:finray-grasp}).}

\subsection[Granular Flow]{\reviewonly{Granular Flow}}
The Panda \textcolor{black}{turned} a sealed hourglass through $180^\circ$ (\examplepanel{j}). Gravity \textcolor{black}{carried} \textcolor{black}{3,468} spherical grains through the 13\,mm neck. Half had cleared the neck by 2.88\,s and all by 3.84\,s from the start of the trial.
\reviewonly{The GPU simulated the full 4.14\,s trial at 3.05 times real time. The handle was fixed to the gripper, so this test measures grain transfer without predicting grip slip.}

\subsection[Drone Handover]{\reviewonly{Drone \textcolor{black}{Handover}}}
We \textcolor{black}{predicted} how much a parcel \textcolor{black}{deformed} during \textcolor{black}{handover} between an x500 quadrotor and the Panda (\examplepanel{k}).
\reviewonly{The reduced structural model \textcolor{black}{deformed} under contact with both grippers and \textcolor{black}{returned} the contact loads to the arm and drone.}
Peak deformation was 5.7\% below the full FEM result, and the \textcolor{black}{handover} ran at 1.70 times real time.
\reviewonly{The reduced model can screen \textcolor{black}{handovers}, with a full-model check for candidates close to the deformation limit.}

\subsection[Flexible-Wing Flight]{\reviewonly{Flexible-Wing Flight}}
We \textcolor{black}{flew} a flexible-wing glider through gusts to predict the bending moment at the wing root (\examplepanel{l}).
\reviewonly{The modal beam \textcolor{black}{supplied} the deformed wing shape to the aerodynamic solver, which \textcolor{black}{updated} the loads during 1-cosine gusts and Dryden turbulence.}
The gust-induced root moment agreed with the full beam model within 4.5\%, and the flight simulation ran at 4.1 times real time.
\reviewonly{This permits repeated comparisons of wing-root loading across gust conditions.}

\subsection[Cloth Folding]{\reviewonly{Cloth Folding}}
\reviewonly{The Panda \textcolor{black}{pulled} a 25\,cm cotton handkerchief off a rail and \textcolor{black}{folded} it on a table to predict where the fabric \textcolor{black}{folded} over itself (\examplepanel{m}).}
\reviewonly{Each finger \textcolor{black}{gripped} at 30\,N, and a mesh of 3,721 nodes and 7,200 triangles at 4.17\,mm spacing \textcolor{black}{resolved} cloth deformation and self-contact.}
\reviewonly{Computing the 14.5\,s fold took 17 minutes.}
\reviewonly{The run permits offline examination of fold formation, whose details depend on the 1\,mm interlayer contact thickness and the lack of continuous collision detection.}

\subsection[Surface Vessel Operation]{\reviewonly{Surface Vessel Operation}}
\reviewonly{A 180\,kg twin-hull vessel \textcolor{black}{followed} waypoints in \examplepanel{n} to predict its motion in a directional sea.}
\reviewonly{Differential stern thrust \textcolor{black}{steered} the vessel through \textcolor{black}{a Joint North Sea Wave Project (JONSWAP) sea} with 120 wave components, a significant wave height of 0.41\,m, and a peak period of 2.69\,s.}
\reviewonly{The 120\,s voyage took about 5\,s to compute.}
\reviewonly{This runtime permits repeated waypoint trials under the specified sea conditions.}

\subsection[Underwater Drone Inspection]{\reviewonly{Underwater Drone Inspection}}
\reviewonly{An eight-thruster underwater drone \textcolor{black}{inspected} two arcs at 250\,m depth to predict tracking error and tether tension (\examplepanel{o}).}
\reviewonly{A mean current of 0.30\,m/s \textcolor{black}{loaded} the 25\,m tether as the drone \textcolor{black}{left} a clump weight, \textcolor{black}{held} station, \textcolor{black}{completed} the inspection, and \textcolor{black}{returned}.}
The roughly 155\,s mission gave an RMS tracking error of 0.18\,m and a peak tether tension of 1.8\,N.
\reviewonly{These outputs can screen routes that avoid structural contact, assuming ideal navigation and an undisturbed current near the structure.}

\subsection[Hair Manipulation]{\reviewonly{Hair Manipulation}}
\reviewonly{The Panda \textcolor{black}{swung} a bundle of 14 hair fibers four times at 1.1\,Hz and 70\,mm amplitude, then \textcolor{black}{held} it still to track fiber motion and contact (\examplepanel{p}).}
\reviewonly{Each fiber \textcolor{black}{had} 60 rod edges with friction and drag, and the fibers \textcolor{black}{varied} in length (261--298\,mm), diameter (60--81\,$\mu$m), and natural curvature.}
The 11\,s motion ran at 1.21 times real time with a 1\,ms step, averaging about five contacting edge pairs and reaching 14.
\reviewonly{The contact count tracks interactions within the moving bundle, even where the displayed centerlines, thickened to 0.5\,mm at 4.001\,s, appear to overlap.}

\subsection{Computation Speed}
We \textcolor{black}{measured} whether each simulation \textcolor{black}{could} keep pace with the task on a Ryzen 7 9700X and RTX 5070 Ti.
\reviewonly{Table~\ref{tab:performance} reports average RTF, the lowest phase-average RTF, and missed step deadlines where available, counting time spent on physics, control, and load exchange (Appendix~\ref{si:timing}). Average RTF values of 1 or higher appear in bold.}
\textcolor{black}{14 of the 16} representative task types ran faster than real time on average, and the eight configurations timed twice after warm-up differed by at most 2.1\% between runs.
\reviewonly{For fixed-rate control\textcolor{black}{,} the step deadline also matters, since the purifier missed 35\% of deadlines despite its mean RTF of 1.13, and individual shell impacts could take 57\,ms against a 1\,ms arm step.}

\subsection[Agentic Parameter Identification]{\reviewonly{Agentic Parameter Identification}}
\romdraft{We \textcolor{black}{asked} an agent to identify \textcolor{black}{the Young's modulus of the ball wall}, effective wall density, and damping time for five synthetic shells representing a size-7 basketball, a size-5 soccer ball, an indoor volleyball, a size-3 handball, and a low-bounce futsal ball.
Each reference model \textcolor{black}{used} its sport's ball size and mass, an assigned stiffness, and damping chosen to match a reference rebound height~\citep{fiba_equipment_2024,ifab_ball_2026,fivb_volleyball_2025,ihf_ball_specs,fifa_futsal_2025}.
The agent \textcolor{black}{proposed} initial values and \textcolor{black}{chose} among indentation, impulse, height, and acceleration observations for a differentiable solver that updates the three properties.
It then \textcolor{black}{checked} the fitted values against the material description while the assigned properties \textcolor{black}{remained} hidden (Appendix~\ref{si:sensitivities}).}

\begin{figure*}[t]
\centering
\includegraphics[width=\textwidth]{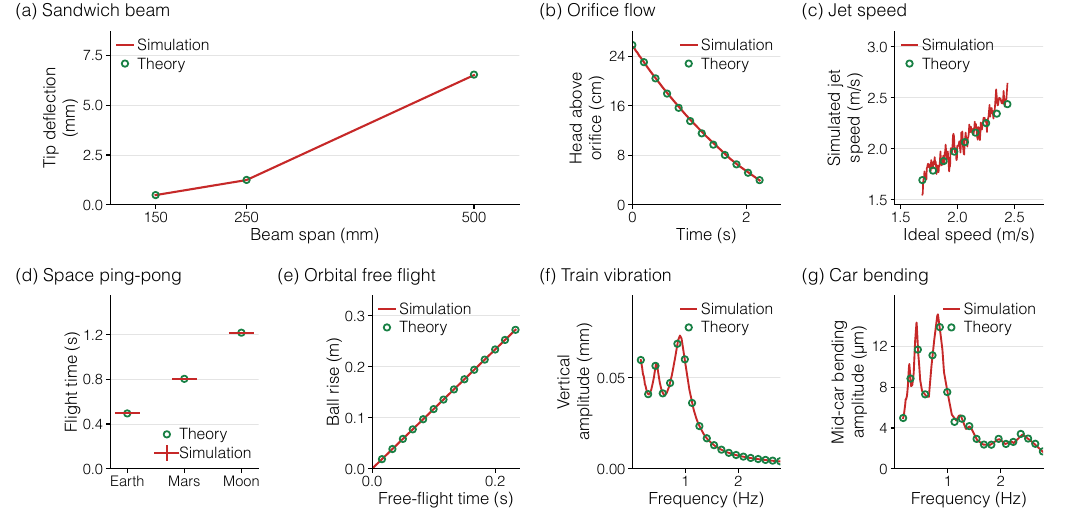}
\caption{\captiontitle{Theoretical validation.} Solid red lines show simulations. Open green circles show theory. (a) Sandwich-beam tip deflection.
(b,c) Tank level and jet speed on the 5\,mm grid. The Torricelli solution uses the simulated mean discharge coefficient and is extrapolated from 0.31\,s back to 0\,s.
(d,e) Paddle-to-paddle airtime on Earth, Mars\textcolor{black}{,} and the Moon (error bars show one standard deviation), and ball motion between impacts in orbit.
(f,g) Vertical car-body motion and mid-car bending amplitude versus rail joint-passing frequency for 64 train speeds.}
\label{fig:theoreticalvalidation}
\end{figure*}

\begin{figure*}[t]
\centering
\includegraphics[width=\textwidth]{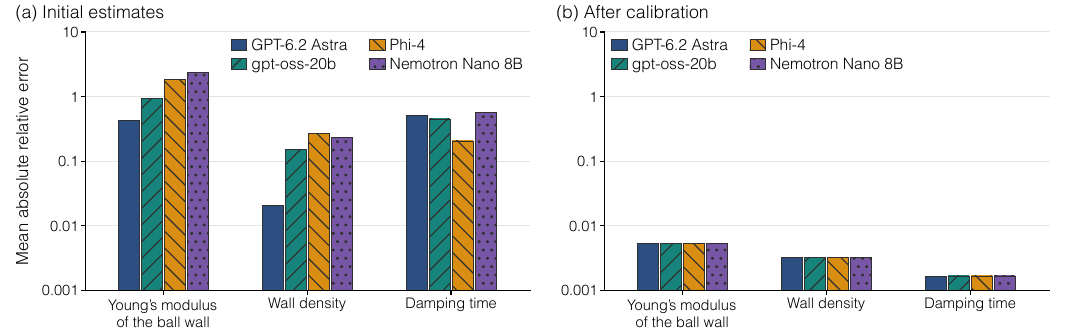}
\caption{\romdraft{\captiontitle{Agent-guided material identification.} Bars show mean errors for four agents, each averaged across five synthetic sports balls. Panels (a) and (b) compare absolute relative errors in \textcolor{black}{the Young's modulus of the ball wall}, density, and damping time before and after fitting by differentiable simulation.} }
\label{fig:sports_agents}
\end{figure*}

\section{Validation}
\textcolor{revisionblue}{We \textcolor{black}{compared} simulated ball motion, pitcher filling, and can deformation with measurements and video from real-world experiments (\hyperref[sec:val-experiment]{Section~\ref*{sec:val-experiment}}).}
We \textcolor{black}{tested} our predictions against analytical models (\hyperref[sec:val-theory]{Section~\ref*{sec:val-theory}}). \romdraft{We then \textcolor{black}{evaluated} how well the agents \textcolor{black}{recovered} material parameters for the five sports-ball models (Section~\ref{sec:val-identification}).}

\subsection{Experimental Validation}
\label{sec:val-experiment}
Appendices~\ref{si:video} and~\ref{si:calibration} describe the video measurements and their sensitivity to camera calibration.
We \textcolor{black}{compared} the simulated tennis-ball rebound heights \textcolor{black}{with those measured in a video of a 1.8}\,m drop (Fig.~\ref{fig:validation}(a)).
\reviewonly{We fitted \textcolor{black}{the model to 19 height measurements from the first rebound and withheld all 10} from the second.}
The fit gave 5.12\,mm RMS error and a first peak of 863\,mm versus 856\,mm on video, while the second peak reached 457\,mm versus 349\,mm.
\reviewonly{The fit reproduced the first peak within 7\,mm but overpredicted the held-out peak by 108\,mm.}

We \textcolor{black}{compared} the arrival of water and the volume collected in the pitcher with the filling video (Fig.~\ref{fig:validation}(b)).
\reviewonly{The simulation \textcolor{black}{prescribed} inflow into a rigid pitcher, and the four recorded volume readings also \textcolor{black}{supplied} the reference levels through the pitcher cross-sectional area.}
Water arrived within 75\,ms of the recording (timing uncertainty 0.2\,s), and the largest differences were 114\,ml in volume and 11.0\,mm in level.
\reviewonly{The largest volume error slightly \textcolor{black}{exceeded} the $\pm100$\,ml reading uncertainty for this accumulation test, and an independent pump test would require a measured inlet flux.}

We \textcolor{black}{compared} the ping-pong ball's water-entry time, projected trajectory, and post-entry speed with video (Fig.~\ref{fig:validation}(c)).
\reviewonly{We used five incoming and seven rising positions to fit and align the trajectory and withheld seven descending positions.}
The ball entered at 0.604\,s versus 0.590\,s on video, within the $\pm20$\,ms timing uncertainty, but the held-out vertical RMS error of 31.2\,mm approached the 40\,mm ball diameter (horizontal RMS error 1.6\,mm).
\reviewonly{The model captured entry timing and the slowdown after resurfacing but underestimated the speed peak near 0.4\,s.}

We \textcolor{black}{compared} the simulated can buckling with \textcolor{black}{a} video of a can compressed by hand (Fig.~\ref{fig:validation}(d)). Both cans narrowed at the waist and folded, supporting the predicted fold pattern. However, visual agreement does not necessarily imply physical accuracy. For example, under axial compression, geometric instability can dominate the overall buckling pattern, while plastic deformation may have a smaller influence on its shape. We further \textcolor{black}{examined} several established mechanics benchmarks in \hyperref[si:nedo-buckling]{Appendix~\ref*{si:nedo-buckling}}, with a NeDO-based implementation for comparison. \textcolor{black}{Figs.~\ref{fig:nedo-buckling} and~\ref{fig:nedo-elastic-beams} \textcolor{black}{compared} the mechanical responses of the FEM and NeDO-based implementations.}

\subsection{Theoretical Validation}
\label{sec:val-theory}
We \textcolor{black}{compared} FEM tip deflections and through-thickness stresses with sandwich-beam theory~\citep{allen1969sandwich} (Fig.~\ref{fig:theoreticalvalidation}(a)).
\reviewonly{The deflection comparison \textcolor{black}{covered} all three spans, and the stress comparison \textcolor{black}{used} the width-averaged profile near mid-span of the 250\,mm beam.}
Deflection agreed within 0.5\% across spans, and the stress profiles agreed within 0.007\% through the faces and core at the sampled section.
\reviewonly{These are static checks. For the undamped release, full FEM and a Timoshenko sandwich-beam model gave fundamental frequencies of 266.90 and 263.37\,Hz, respectively. This difference accumulates to about 3.5 cycles in 1\,s (Appendix~\ref{si:theory}).}

We \textcolor{black}{compared} the outlet jet speed with Bernoulli's prediction and the falling tank level with Torricelli drainage (Fig.~\ref{fig:theoreticalvalidation}(b,c)).
\reviewonly{The jet comparison \textcolor{black}{accounted} for travel time, and the level calculation \textcolor{black}{used} the mean discharge coefficient $C_d=0.997$ obtained from the 5\,mm simulation.}
Mean jet speed was 1.8\% above theory, and the maximum level difference was 2.70\,mm.
\reviewonly{The level agreement supports the time dependence at this coefficient, but using 0.997 for a sharp-edged outlet with a typical coefficient near 0.6 would underestimate its drainage time~\citep{lienhard1984velocity}.}

We \textcolor{black}{compared} planetary ball flight with vacuum predictions and orbital flight with a constant-velocity trajectory (Fig.~\ref{fig:theoreticalvalidation}(d,e)).
\reviewonly{The planetary returns \textcolor{black}{shared} a 0.30\,m target rise, and the orbital reference \textcolor{black}{started} from the first saved state between paddle and wall contact.}
Mean airtimes of 0.500, 0.804, and 1.217\,s on Earth, Mars, and the Moon agreed with theory within 1.1\%, and the orbital positions stayed within 0.06\,$\mu$m of the reference.
\reviewonly{These comparisons support paddle timing during free flight, while impact loads and base recoil require separate checks.}

We \textcolor{black}{compared} train vibration at 64 speeds with an independent frequency-response solution and separately \textcolor{black}{compared} the reduced car body with full structural FEM (Fig.~\ref{fig:theoreticalvalidation}(f,g)).
\reviewonly{The speed sweep \textcolor{black}{used} Demir's vehicle parameters~\citep{demir2016suspension} and \textcolor{black}{compared} amplitudes above 20\% of each reference peak, while the structural comparison \textcolor{black}{used} harmonic loads.}
Maximum differences in the sweep were 0.26\% for vertical motion, 0.34\% for pitch, and 3.94\% for mid-car bending, and the separate full-FEM comparison gave at most 0.48\% difference in mid-car response.
\reviewonly{These checks quantify error for the assumed vehicle, while predicting a particular train's resonance speeds requires measured car-body and suspension properties.}

\subsection[Parameter Recovery]{\romdraft{Parameter Recovery}}
\label{sec:val-identification}
\romdraft{We \textcolor{black}{compared} the properties recovered by four agents with the assigned modulus, effective wall density, and damping time of five synthetic sports balls (Fig.~\ref{fig:sports_agents}(a,b)).
With the assigned properties hidden, each agent proposed initial values and selected observations for the same differentiable solver.
Despite different initial estimates, each agent reached mean absolute relative errors of 0.0053, 0.0033, and 0.0017 for modulus, density, and damping time, respectively, at the reported precision.
The largest individual error was 1.29\% in these tests, where the reference and fitted models shared the same mesh and material law.}

\section{Conclusion}
We developed \simname{} to couple robot dynamics with models of deformable solids, liquids, and grains, using model reduction and GPU parallelization to accelerate multiphysics simulation. Across 16 representative task types, 14 ran faster than real time on average on a gaming PC. We evaluated the accuracy of the simulated physical responses through comparisons with experiments and analytical solutions. These results demonstrate the feasibility of real-time multiphysics simulation for a range of robotic interactions.
To adapt \simname{} to unfamiliar physical environments, we integrated an AI agent that selects informative measurements, guides material parameter estimation through differentiable simulation, and assesses the physical plausibility of the estimated parameters. \textcolor{black}{We also ran this workflow using locally deployed AI models}, enabling real-to-sim parameter identification without reliance on cloud services or extensive expertise in physics simulation.

By combining real-time multiphysics simulation with AI-assisted material parameter identification, \simname{} could provide a unified physical framework for robot design, planning, control, and learning across complex physical phenomena, including nonlinear deformation, fluid dynamics, and fluid–structure interactions, and in unfamiliar environments, from the deep sea to outer space. Material parameter identification from video observations could further simplify real-to-sim modeling without specialized material characterization experiments, reducing reliance on physical trials and data collection. Ultimately, we envision physics simulation becoming an integral component of embodied AI, enabling robots not only to learn from physical interactions but also to anticipate the physical consequences of their actions in environments they have never encountered before.

\begingroup
\makeatletter
\@for\basekey:=allen1969sandwich,an2008cubature,cao2026dlolab,chen2025rodid,chen2026robosimstudio,chrono_extended_docs,craig1968coupling,cross1999dynamictennis,demir2016suspension,dignall2004tennis,du2022diffpd,faure2012sofa,genesis_extended_docs,goury2018fast,han2023convex,hu2024soilfit,klar2016drucker,korner2005lattice,lienhard1984velocity,mujoco_physics_docs,omniphysics_docs,peng2018sim,sofaoptimus\do{\expandafter\def\csname basecite@\basekey\endcsname{}}
\let\originalbibitem\bibitem
\RenewDocumentCommand{\bibitem}{o m}{%
  \par\ifcsname basecite@#2\endcsname\color{black}\else\color{reviewblue}\fi
  \IfNoValueTF{#1}{\originalbibitem{#2}}{\originalbibitem[#1]{#2}}}
\makeatother
\bibliographystyle{unsrtnat}
\bibliography{references}
\endgroup

\clearpage
\begingroup
\color{reviewblue}
\section*{Appendix}
\setcounter{subsection}{0}
\renewcommand{\thesubsection}{\Alph{subsection}}
\renewcommand{\thesubsectiondis}{\thesubsection.}
\renewcommand{\theHsubsection}{supp.\arabic{subsection}}

\subsection{Constitutive Models and Discretization}
\label{si:materials}

\paragraph*{Robot and rigid bodies}
The robot is a Franka Panda described by the MuJoCo Menagerie geometry and inertial parameters. Its dynamics use
recursive Newton--Euler, composite rigid-body\textcolor{black}{,} and articulated-body algorithms. The model has seven arm joints and a slide
coordinate shared by both fingers. A computed-torque controller runs at 1\,kHz. Inverse kinematics supplies joint
references planned within published motion bounds. Torques are limited to 87 and 12\,N\,m for the respective
joint groups, with a rate limit of \textcolor{black}{1,000}\,N\,m/s. Interaction loads enter through Equation~\eqref{eq:interface}.

The gripper closes at a commanded speed and applies a commanded force in contact; its gains and friction are
model parameters. Rigid contact between links, pads, the table and free bodies uses Moreau--Jean time stepping
with Coulomb friction, projected Gauss--Seidel and an Alart--Curnier Newton refinement. The orbital example has
a floating base. Finger motion is prescribed for the can compression and the Fin Ray cylinder grasp.

\paragraph*{Deformable solids and shells}
Solid objects use linear elasticity in a floating body frame or compressible neo-Hookean elasticity,
\begin{equation}
 W=\frac{\mu}{2}(I_1-3-2\ln J)+\frac{\lambda}{2}(\ln J)^2,
\end{equation}
where $I_1=\mathrm{tr}(F^\top F)$ and $J=\det F$ for deformation gradient $F$, and $\mu,\lambda$ are Lam\'e parameters. Solid models include layered structures. \textcolor{black}{10-node} tetrahedra discretize objects. Compliant fingers use
20-node hexahedra (H20), with tetrahedral tips for the hybrid design and an all-hexahedral mesh for Fin Ray fingers. A mean-dilatation formulation handles nearly incompressible neo-Hookean materials.
Contact with rigid faces uses surface quadrature, a normal penalty $p=\epsilon_N\langle-g\rangle$,
regularized Coulomb friction and normal damping. The pad penalty is $\epsilon_N=200E/h_e$, with element size
$h_e$; the table penalty is softer.

Backward Euler advances held solids at the arm's 1\,ms step and uses a nominal 10\,ms step outside robot contact.
Rayleigh damping, $C=\beta K$ with $\beta=h/2$ for time step $h$, suppresses unresolved vibration, so grasp deformation is
mostly quasi-static. Release impacts use generalized-$\alpha$ substeps~\citep{chung1993time},
$\rho_\infty=0.8$, sized to the penalty contact period.

Thin shells use the Belytschko--Lin--Tsay four-node element~\citep{belytschko1984explicit}, five
through-thickness points, hourglass control~\citep{flanagan1981hourglass}, plane-stress $J_2$ plasticity with
isotropic hardening, and explicit central differences. The repeated ping-pong task includes rigid-body projection,
sealed ideal gas and generalized Maxwell viscoelasticity. Ambient pressure and ball temperature therefore affect
its shell response. Each impact starts with an undeformed shell; dents and vibration do not persist between impacts.

\paragraph*{Stress in the can wall}
\phantomsection\label{si:can-stress}
Stress describes the internal force transmitted per unit area across an imaginary cut through a material. Its normal and shear components depend on the orientation of the cut. As the can wall bends into a tight fold, nearby regions can carry very different stresses. A local rise relative to the surrounding wall is a stress concentration. The shell model combines the stress components into a von Mises equivalent stress to assess yielding. In Fig.~\ref{fig:capabilities}(d), white to red represents 0 to 300\,MPa. The colors show the predicted stress field; the recorded fold shape alone does not measure it.

\paragraph*{Can shell sensitivity}
Mesh refinement and hourglass control changed the simulated post-buckling force plateau
from 814 to 352\,N without convergence. The hand-compression comparison therefore assesses
the collapse shape only.

\paragraph*{Liquids: lattice Boltzmann CFD}
Liquid motion is governed by viscous fluid mechanics. In the low-Mach, nearly constant-density limit,
LBM recovers the incompressible Navier--Stokes equations~\citep{kruger2017lattice},
\begin{equation}
\begin{aligned}
 \nabla\cdot\boldsymbol v &= 0,\\
 \rho_0 D_t\boldsymbol v &= -\nabla p+\nabla\cdot\boldsymbol\tau+\rho_0\boldsymbol g,
\end{aligned}
\label{eq:liquid}
\end{equation}
where $D_t$ is the material derivative and $\boldsymbol\tau$ is the Newtonian viscous stress.
Low-Mach laminar benchmarks compare LBM predictions of pressure drop, lift\textcolor{black}{,} and drag with finite-element and finite-volume results~\citep{geller2006benchmark}. Accuracy depends on resolution, boundary treatment and flow regime.

Water uses a three-dimensional, 19-velocity (D3Q19) lattice with two-relaxation-time (TRT) collision~\citep{ginzburg2008trt}, Guo forcing, Smagorinsky eddy
viscosity and free-surface mass tracking~\citep{korner2005lattice,thurey2009stable}. Moving rigid boundaries impose
no slip and return momentum-exchange forces~\citep{wen2014galilean}. Liquid displaced by a moving wall is
redistributed over the free surface while conserving mass. Task cells are 2 to 5\,mm; boundary layers are
unresolved and eddy viscosity supplies subgrid dissipation. Surface tension and wetting are omitted.

\paragraph*{Granular media: material point mechanics}
Sand is a frictional elastoplastic material: elastic stress accumulates before yielding and plastic
flow is governed by a Drucker--Prager law in Hencky strain~\citep{klar2016drucker}. It is discretized with moving least-squares MPM (MLS-MPM),
affine particle-in-cell (APIC) transfer and quadratic B-splines~\citep{hu2018mlsmpm}. The yield cone is fitted to Mohr--Coulomb in triaxial
compression. This material law describes granular yielding separately from the liquid's
viscous stress law. A Courant--Friedrichs--Lewy (CFL) condition sets the explicit step. Moving colliders impose frictional boundary conditions, and
the grid momentum change gives their reaction. Density, elasticity\textcolor{black}{,} and friction angle specify the material.

\paragraph*{Granular media: soft-sphere contact}
The hourglass is 136\,mm tall with a 13\,mm neck. Each sphere is 2.4\,mm in diameter and has density \textcolor{black}{2,500}\,kg/m$^3$. A normal spring and dashpot resist overlap. A tangential spring with damping tracks slip up to the Coulomb limit, with friction coefficients of 0.45 between grains and 0.22 against glass. Contact torques update spin. These coefficients were not fitted to sand.

\paragraph*{Aerodynamics}
Rotor loads use blade element momentum theory~\citep{leishman2006principles}, Prandtl losses, a skewed-wake
correction and airfoil polars~\citep{sharpe2025neuralfoil}, stored in tables for use during simulation. Drone airframe loads
are interpolated from offline LBM wind-tunnel calculations. Rotor interaction, ground effect and downwash on the
payload are omitted.

A flexible wing uses a finite element beam coupled to an unsteady vortex lattice, with Wagner lag and
apparent mass~\citep{jones1940unsteady,theodorsen1935general}. Structural displacement and velocity alter the
aerodynamic boundary condition; air loads are projected back onto the beam coordinates. Flying balls use a
Reynolds-number-dependent sphere drag correlation, buoyancy\textcolor{black}{,} and added mass, so ambient gas properties affect
motion through the force laws.

\paragraph*{Hair and cloth}
Hair fibers use discrete elastic rods~\citep{bergou2008rods}, with node positions and edge twist,
stretching, bending\textcolor{black}{,} and twisting energies. Implicit Euler is solved by Newton iterations in the native CPU
engine. Cylinder drag and regularized frictional contact provide external loads. In the hair task,
root reactions are returned to the held clamp with a one-arm-step lag. The bundle contains 14 fibers with 60 edges each. The fibers have uneven
lengths, diameters\textcolor{black}{,} and natural curvatures, with fiber--fiber contact and friction.

The cloth mesh contains \textcolor{black}{3,721} nodes and \textcolor{black}{7,200} triangles. Cloth uses an orthotropic St Venant--Kirchhoff membrane on triangles, quadratic bending and per-face air drag.
Membrane stiffness is mapped from cotton-poplin measurements~\citep{clyde2017woven}; bending rigidity is
specified independently of the membrane thickness using a cotton-weave bending reference~\citep{ozdil2014drape}.
A MuJoCo-style soft-constraint formulation~\citep{todorov2012mujoco}
handles contact and friction, including self-contact. The native primal Newton solver computes cloth and robot
accelerations in one constraint problem at the 1\,ms arm step. Collision thickness, contact stiffness
and the absence of continuous collision detection affect folding behavior.

\paragraph*{Surface and underwater vehicles}
Marine vehicles use six-DOF hydrodynamic models~\citep{fossen2021handbook}, retaining rigid-body and added-mass
inertia, hydrostatic restoring loads, damping\textcolor{black}{,} and propulsor dynamics. The surface vessel combines a Cummins-type
radiation-memory model with nonlinear hydrostatics, wave excitation and maneuvering loads. Radiation and
added-mass coefficients come from Capytaine boundary-element method (BEM) calculations~\citep{ancellin2019capytaine};
selected viscous coefficients come from offline LBM captive runs. Incident waves are represented by a
finite directional spectrum. The underwater drone uses a Fossen model with CAD-based added mass, LBM-derived
translational damping, current\textcolor{black}{,} and a lumped-mass tether with hydrodynamic drag. Both vehicles share a direct-current (DC) motor
and blade-element propeller model whose thrust depends on shaft speed and local inflow. These reduced
hydrodynamic models run during the missions; full fluid fields are not computed.

\subsection{Load Exchange and Environmental Inputs}
\label{si:coupling}

\paragraph*{Robot--solid and drone--solid interfaces}
The arm and held FEM object advance together at 1\,ms. The object returns pad forces and a condensed contact
tangent; the arm advances with their linearization, and the object is recomputed at the new pad poses.
The interface iterates until force mismatch is below $10^{-3}$ of the grip target. Grasp examples average 1.02
to 1.03 iterations, with contact-work mismatch below 0.1\,\%. The interface works with full and reduced objects.
During drone \textcolor{black}{handover}, both grippers contact the parcel, which returns loads to the arm and drone; the drone
uses the parcel load accepted in the previous step.

\paragraph*{Robot--container--liquid interface}
A free rigid cup is held by friction. At each arm step its actual motion updates the LBM boundaries.
The returned mean liquid force and torque load the cup in the next step. For carried water, an added-mass
split includes water mass in the cup's implicit step and exchanges the remaining force explicitly.

\paragraph*{Robot--container--granular interface}
The hourglass handle is fixed to the Panda gripper. The wrist turns through $180^\circ$ from 0.48 to 2.88\,s. Grain contacts use the local velocity of the moving glass wall. Grain loads do not feed back to the wrist. In the separate MPM sand example, cup and finger loads enter the rigid-body dynamics.

\paragraph*{Other interfaces}
The paddle receives each shell impact's impulse over the overlapping arm steps. The beer-pong ball is rigid
when immersed: it moves the LBM boundary and receives buoyancy, drag, added mass and wave damping from an
analytic hydrodynamic model. The tennis ball leaves the floor with the velocity obtained from the FEM contact solve.
The reported restitution is the ratio of the outgoing to incoming normal speed.
The purifier connects two liquid domains through a specified flux and an analytic
falling stream. Direct two-way coupling between a deforming FEM/ROM surface and LBM or MPM is not yet implemented.
The aeroelastic wing supplies a structural ROM--air interface: deformation changes the air loads, and those
loads act on the reduced structure.

\paragraph*{Environment}
Gravity changes body forces and robot dynamics; ambient gas changes drag, buoyancy\textcolor{black}{,} and added mass; pressure
changes sealed-shell loading; temperature changes shell properties and enclosed gas. Gas density follows
$\rho_\infty=p_\infty\mathcal M/(RT)$, with molar mass $\mathcal M$, and internal pressure follows the
ideal-gas law. ABS modulus is interpolated from temperature-dependent data, and yield stress is scaled with the
modulus. These relations determine how the specified conditions affect the interaction.

Table~\ref{tab:space_details} gives the settings and simulated outcomes for the four runs timed in Table~\ref{tab:space}.
Orbital airtime is the paddle--wall round trip.

\begin{table}[!ht]
\color{reviewblue}
\centering
\tablecaption{\captiontitle{Space ping-pong settings and simulated outcomes.} Mean airtime per bounce increased from 0.500\,s on Earth to 0.804\,s on Mars and 1.217\,s on the Moon. \textcolor{black}{Airtime in orbit includes the round trip from the paddle to the wall and back.}}
\label{tab:space_details}

\small
\renewcommand{\arraystretch}{1.12}
\setlength{\tabcolsep}{2pt}
\begin{tabular*}{\columnwidth}{@{\extracolsep{\fill}}lrrrr@{}}
\toprule
 & Earth & Mars & Moon & Orbit \\
\midrule
Gravity (m/s$^2$)       & 9.81  & 3.71  & 1.62  & 0     \\
Ambient pressure (kPa) & 101.3 & 0.6 & 0 & 0 \\
Gas density (kg/m$^3$)  & 1.2   & 0.014 & 0     & 0     \\
Ball temperature ($^\circ$C)
                        & 20    & $-50$ & 20    & 20    \\
ABS modulus (GPa)       & 2.32  & 2.83  & 2.32  & 2.32  \\
Overpressure (kPa)      & 0     & 78.0  & 101.3 & 101.3 \\
\addlinespace[3pt]
Paddle hits    & 24    & 15    & 10    & 27    \\
Airtime per bounce (s)  & 0.500 & 0.804 & 1.217 & 0.444 \\
Relative impact speed (m/s)
                        & 2.50  & 1.52  & 1.01  & 1.36  \\
Restitution             & 0.921 & 0.977 & 0.976 & 0.976 \\
Base displacement (m) & 0 & 0 & 0 & 0.19 \\
Base rotation ($^\circ$) & 0 & 0 & 0 & 73.5 \\
\bottomrule
\end{tabular*}
\end{table}

\subsection{Governing Balances and Interface Forces}
\label{si:balances}

A scenario specifies geometry, initial state, robot commands, material parameters and environmental conditions.
We collect environmental inputs as
\begin{equation}
 \mathcal E=(\boldsymbol g,p_\infty,\rho_\infty,\mu_\infty,T),
\end{equation}
where $\boldsymbol g$ is gravity and the other quantities describe ambient pressure, density, dynamic
viscosity and absolute temperature. Material parameters $\boldsymbol\theta_i$ include elastic moduli, density, yield
parameters and friction coefficients required by model $i$. We can vary them to represent different materials.
Temperature-dependent properties and gas density are derived from the conditions where the corresponding model
is available.

Each mechanical model balances inertia, internal response and external interaction. For a solid,
\begin{equation}
 M\ddot u+C\dot u+f_{\mathrm{int}}(u;\boldsymbol\theta)
 =f_{\mathrm{ext}}(\mathcal E)+f_{\mathrm{intf}},
 \label{eq:si-solid}
\end{equation}
Here $u$ is displacement, $M$ and $C$ are the mass and damping matrices, and
$f_{\mathrm{int}}$ denotes internal forces. We separate external loads into $f_{\mathrm{ext}}(\mathcal E)$, which includes gravity and prescribed boundary loads, and $f_{\mathrm{intf}}$, which represents forces exchanged across model interfaces. The liquid solver computes viscous fluid
momentum transport. The granular model uses either elastoplastic material points or frictional spheres. In the hourglass example, boundary motion is prescribed. The robot advances articulated dynamics
under commanded torques and interaction loads.

At a mechanical interface, kinematic relations apply equal and opposite forces to the two bodies. With interface
force $\boldsymbol f$ and point-velocity Jacobians $J_a,J_b$,
\begin{equation}
 Q_a=J_a^\top\boldsymbol f,\qquad Q_b=-J_b^\top\boldsymbol f.
 \label{eq:interface}
\end{equation}
Moments use angular-velocity Jacobians in the same way. Moving boundaries supply their pose and velocity to the
material solver, which returns forces and torques. Structural \textcolor{black}{ROMs} receive these loads projected onto their reduced coordinates.

\subsection{Nonlinear Fin Ray Cylinder Grasp}
\label{si:finray-grasp}
In the cylinder grasp shown in Fig.~\hyperref[fig:capabilities]{\ref*{fig:capabilities}i}, two symmetric Fin Ray fingers close around a rigid cylinder of radius 20\,mm. We solve for one root-clamped finger and mirror its displacement field. Its 264 H20 elements use the compressible neo-Hookean energy in Section~\ref{si:materials}, with assumed small-strain Young's modulus $E=50$\,MPa and Poisson ratio $\nu=0.40$. For the full-order accuracy comparison, we solve 29 quasi-static equilibria at 1\,mm increments in finger travel. Frictionless radial penalty contact acts at the inner-face nodes with a stiffness of 200\,kN/m per node.

Full-order displacement snapshots at cylinder centers 67 and 75\,mm from the finger root define the reduction basis. \textcolor{black}{CMS} partitions the finger into three substructures. \textcolor{black}{POD} supplies eight shared interface modes, extended statically into the interiors, and six interior modes per substructure. This reduces \textcolor{black}{6,915} free coordinates to 26. Positive empirical cubature weights fit the projected internal forces in the training states and the undeformed tangent stiffness. The reduced solver evaluates the material response at 400 of the \textcolor{black}{7,128} integration points and checks every candidate contact node.

Fig.~\ref{fig:si_finray_force} compares the force throughout closure at the held-out cylinder center of 71\,mm. The final force per finger was 13.48\,N, versus 13.41\,N for full nonlinear FEM with identical contact (0.53\,\% relative error). The largest nodal position error over all 29 positions was 0.077\,mm.

For dynamic timing, the jaw gap \textcolor{black}{followed} a quintic trajectory from 72 to 16\,mm in 1\,s. We \textcolor{black}{included} finger inertia and moving-root acceleration and \textcolor{black}{integrated} \textcolor{black}{with the second-order backward differentiation formula (BDF2)} at 1\,ms after a backward Euler start. Each Newton update \textcolor{black}{used} the current material tangent. Testing the residual before assembling the tangent and batching the cubature projections reduced median wall time from 1.958 to 0.429\,s ($4.56\times$). The final force was 13.48\,N per finger. Halving the time step changed force by at most 0.24\,N and nodal position by at most 0.021\,mm at matched times.

\begin{figure}[!t]
\color{reviewblue}
\centering
\includegraphics[width=\columnwidth]{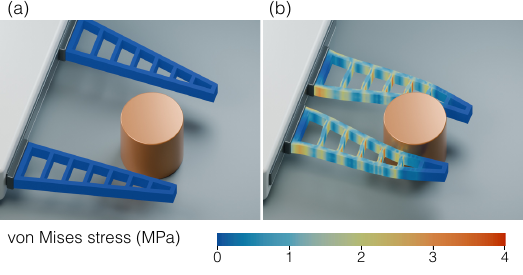}\par\smallskip
\includegraphics[width=\columnwidth]{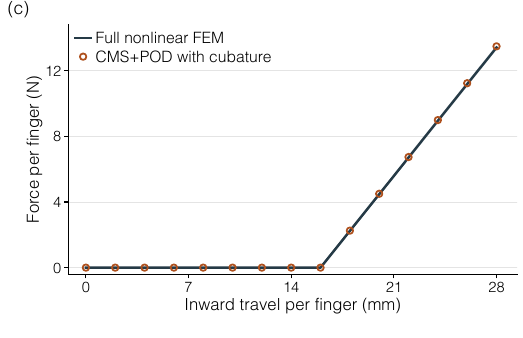}
\caption{\captiontitle{The reduced fingers at the start (a) and end (b) of the held-out cylinder grasp.} Finger color shows von Mises stress from the current Cauchy stress tensor, averaged at shared H20 nodes. The color scale is fixed across the grasp. Panel (c) shows normal force per finger over the same closure. Both models use the same mesh and frictionless radial contact. Markers show every second reduced-model equilibrium.}
\label{fig:si_finray_force}
\end{figure}

\subsection{Model Reduction and Computational Settings}
\label{si:reduction}

\paragraph*{Structural ROMs}
For basis $B$ and reduced coordinates $z$, $u\approx Bz$. Galerkin projection gives
\begin{equation}
 M_r\ddot z+C_r\dot z+B^\top f_{\mathrm{int}}(Bz)
 =B^\top(f_{\mathrm{ext}}+f_{\mathrm{intf}}),
 \label{eq:rom}
\end{equation}
where $M_r=B^\top MB$, $C_r=B^\top CB$, and rigid motion is retained in the floating-frame formulation.
Contact is evaluated on the reconstructed surface, $u_c=B_cz$, and the physical force returns as $B_c^\top f_c$.

Linear objects use a load-dependent Ritz basis~\citep{wilson1982ritz}. Static pad-load responses on the graspable
faces are compressed by mass-weighted \textcolor{black}{POD} and combined with fixed-interface modes in Craig--Bampton
form~\citep{craig1968coupling}. The deformable cylinder with \textcolor{black}{18,207} \textcolor{black}{DOF} uses 40 static, 10 interior\textcolor{black}{,} and six rigid modes, built in
45\,s. For nonlinear materials, task snapshots provide a POD basis and
energy-conserving sampling and weighting (ECSW)~\citep{farhat2014dimensional} restricts nonlinear force evaluation to weighted elements.
The tennis-ball basis, trained on floor impacts, reduces \textcolor{black}{27,783} degrees of freedom to 46.
The rail car body retains five elastic coordinates from \textcolor{black}{36,960} structural degrees of freedom in addition to its rigid motion.
The wing basis consists of beam natural modes.

An alternative substructuring method divides the mesh into eight modules with METIS~\citep{karypis1998metis} and
builds local pad-load bases, followed by global compression and nonlinear ECSW where needed. Cylinder builds take
3.2\,s for linear and 8.0\,s for neo-Hookean material. The task results use the pad-load and task-trained bases;
substructuring is an additional construction option. Each basis depends on the object, material and
response range it represents. New configurations can require rebuilding or extending the basis from the physical model.

\paragraph*{GPU-parallel liquid CFD}
LBM streaming and collision run on the GPU. An artificial liquid sound speed of 6 to 16\,m/s
allows a practical weakly compressible time step. The characteristic Mach number is approximately 0.1; larger local
velocities and a velocity limiter affect some tasks. Grid spacing, Mach number and the free-surface
treatment determine the accuracy of this liquid calculation.

\paragraph*{GPU-parallel granular mechanics}
The Warp SSDEM solver finds neighbors on a spatial grid and advances grain translation and spin in single precision. Halving the time step from 143 to 71.4\,$\mu$s changed the time for all grains to clear the neck from 3.84 to 3.96\,s. The separate Drucker--Prager MPM sand example remains available.

\paragraph*{Event-based shell computation}
A ping-pong ball is rigid in flight; each table, paddle or wall impact triggers a 600-element shell solve that returns
outgoing velocity and spin. The can instead needs a full shell throughout compression, on a \textcolor{black}{33,488}-element GPU
mesh. Mass scaling adds 74\,\% mass and shell loading runs 25 times faster than the reported finger motion.
Peak kinetic energy is approximately 1.3\,\% of internal energy while contact forces act in the
five-point dent check. The GPU element update reduces register pressure while retaining the uniform mesh,
five through-thickness points and constitutive arithmetic. Buckling remains slower than real time.

\subsection{Response Sensitivities for Parameter Identification}
\label{si:sensitivities}

Let $\hat y_i(\boldsymbol\theta)$ denote the simulated response corresponding to measurement $y_i$.
For the selected observations, the local change in the predicted responses is
\begin{equation}
 \delta\hat{\boldsymbol y} \simeq J\,\delta\boldsymbol\theta,
 \qquad J_{ij}=\frac{\partial\hat y_i}{\partial\theta_j}.
\end{equation}
A zero column means that the selected observations are locally insensitive to that parameter.
Linearly dependent columns leave at least one combination of parameter changes indistinguishable
to first order. The sensitivities guide observation selection and the numerical fit.
After fitting, the agent checks the parameter units and compares the inferred values with the specimen description and available material evidence.

\paragraph*{Sports-ball reference models}
The basketball, soccer ball, indoor volleyball, handball, and futsal ball have circumferences of 760, 690, 660, 590, and 630\,mm and masses of 600, 430, 270, 450, and 420\,g, respectively. In the same order, the assumed wall thicknesses are 3, 3, 2, 4, and 3.2\,mm and the gauge pressures are 55, 80, 30.5, 30, and 65\,kPa. The effective wall density assigns the total moving mass to the wall volume. Damping times of 600, 350, 590, 690, and 1,630\,$\mu$s give first rebound heights of 1.065, 1.445, 0.632, 0.998, and 0.575\,m from drops of 1.80, 2.00, 1.00, 2.00, and 2.00\,m, respectively~\citep{fiba_equipment_2024,fifa_testing_2026,fivb_ball_test,ihf_ball_specs,fifa_futsal_2025}. These rebounds set the reference response; validation of individual balls would require specimen measurements.

Each axisymmetric model has 40 meridional elements and 80 displacement coordinates. It includes membrane elasticity, meridional bending, pressure prestress, a linear adiabatic gas-volume response, stiffness-proportional wall damping, and frictionless penalty contact. The inverse and reference solves share the same mesh and constitutive law. Available observations are indentation under balanced 1\,N pole loads, impact impulse, center-height samples, and free-fall acceleration. We add independent Gaussian noise with standard deviations of 0.5\% for indentation and impulse and 0.1\,mm for height. A least-squares solver uses implicit forward sensitivities of the converged contact solve. The material review is advisory; every identifiable fit proceeds to ROM comparison.

Per specimen, 0.35\,m impact snapshots from a nominal material supply a common POD basis that retains vertical translation. The full and reduced models use 50\,$\mu$s Newmark steps. The root-mean-square error (RMSE) in height weights each of 40 samples spaced 0.5\,ms apart from first contact and 31 subsequent free-flight samples spaced 4\,ms apart equally. Solve times are medians of five single-thread CPU runs after warm-up and exclude model preparation, fitting, and inference.

\subsection{Additional Simulation Runs in the Film}
\label{si:film-runs}

\paragraph*{First-rebound fit}
The filmed drop provides a trajectory-based fit separate from the compression and impulse tests on pressurized tennis balls. We fitted three effective shell properties to 19 heights from the first rebound, spanning 0.073--0.807\,s after contact. We used a fixed 41-coordinate FEM basis and forward sensitivities in bounded least squares on the log parameters. At the 45-evaluation limit, the fit returned a Young's modulus of 24.81\,MPa, shell density of 1,102\,kg/m$^3$ and stiffness-proportional damping time of 210.1\,$\mu$s. The RMS residual on those same heights was 5.12\,mm. The trajectory alone does not establish a unique parameter triple. Online GPT-6.2 Astra and local Phi-4 each rated all three values physically plausible. Fig.~\ref{fig:validation}a shows the first 1.5\,s after release.

\paragraph*{Whole-task timing}
We timed the entire 4.96\,s grasp-and-drop sequence separately from the impact benchmark in Table~\ref{tab:performance}. Its 496 control frames include five impacts. They took 190.82\,s with 27,783 full coordinates and 2.915\,s with 46 reduced coordinates. The reduced run therefore advanced at 1.70 times real time.

\paragraph*{Moon--Mars rally}
Table~\ref{tab:space} times each environment separately. In the filmed rally, the two-paddle demonstration prescribes the paddle motions and solves for ball flight and shell impact. Crossing the net switches the local acceleration between 0.165 and 0.378 times terrestrial gravity. The ball retains its material temperature across the net. The flight model includes atmospheric drag on the Mars side and zero gas drag on the Moon side. A Coulomb coefficient of 0.25 at the paddle and table transfers tangential impulse to the ball. Starting from zero spin, its angular speed reached 2.45\,rad/s after the first paddle strike and 46.18\,rad/s after the first table contact.

\paragraph*{Fields shown in the film}
In the \textcolor{black}{pitcher}, submerged arrows show the in-plane components of the 3\,mm LBM velocity field on its central section. The free jet above the surface follows the prescribed inflow and a ballistic stream model. The film replays the original beer-pong throw with shell deformation on impact and rigid-ball buoyancy and drag in water. Fig.~\ref{fig:validation}c uses a separate fit to the same recording to initialize the water-entry replay. In the can close-up, color gives the maximum von Mises stress across the shell thickness on a fixed 0--300\,MPa scale, saturated above 300\,MPa. Fig.~\ref{fig:validation}d compares collapse shapes.

\subsection{Computation-Speed Measurements}
\label{si:timing}

For Table~\ref{tab:performance}, we timed the physics solve, control, and load exchange. We excluded initial construction and placement, rendering, and logging. The \hyperref[si:beam-timing]{static beam timings} below include construction because a static solve has no simulated duration. We timed the rail, drainage, and cylinder-grasp runs separately. Can compression, purifier filling, the hourglass flip, wing flight, cloth folding, the two marine vehicles, and hair each used one run. The beam ROM uses the median of three runs. The remaining entries average two runs.

\paragraph*{Hourglass flip}
The GPU advanced 4.14\,s in 1.358\,s across 207 synchronized blocks of 20\,ms, with 140 particle steps per block. The RTFs before, during\textcolor{black}{,} and after wrist rotation were 3.19, 3.11\textcolor{black}{,} and 2.89. No block missed its 20\,ms deadline. Timing excludes initialization, wrist trajectory preparation, state readback\textcolor{black}{,} and rendering.

\paragraph*{Impact and compression}
The liquid-entry RTF of 1.27 covers the interval with active liquid simulation. The full throw reaches
2.15. For the repeated ball task, each shell impact takes approximately 57\,ms against a 1\,ms arm step.
The can uses \textcolor{black}{33,488} full shell elements on a uniform 1\,mm mesh with five through-thickness points.
Finger displacements and reactions stay on the GPU during integration. The solver updates contact forces every shell step and rebuilds the self-contact candidate list every 100 steps.
From first contact to peak compression, each finger travels 31.72\,mm and its filtered reaction reaches 139.3\,N.
The \textcolor{black}{588,300} explicit steps take 15.45\,s of wall time (about \textcolor{black}{38,100} shell steps/s), including synchronized progress checks.
With 25-fold load-rate scaling, this interval spans 1.664\,s on the finger-motion clock (RTF 0.108)
and 0.06656\,s on the shell clock (RTF 0.00431). The separate 70\,N dynamic-arm dent uses a different loading protocol.

\paragraph*{Beam, drainage, rail\textcolor{black}{,} and gripper}
\label{si:beam-timing}
The static sandwich beam has no simulated duration. Construction, assembly\textcolor{black}{,} and solution on the
finest mesh take 20.4, 25.4\textcolor{black}{,} and 49.3\,s for spans of 150, 250\textcolor{black}{,} and 500\,mm, respectively.
For the dynamic release, one CPU core advanced \textcolor{black}{100,000} steps of 10\,$\mu$s each and evaluated tip displacement and core shear stress at every step. Full FEM took 86.66\,s in one run. The 64-mode ROM took 0.107\,s (median of three). Both timings exclude assembly and factorization. The ROM timing also excludes the 0.258\,s eigensolve. We did not measure phase minima or missed deadlines for this test.
The drainage solver uses Warp on an initially idle GPU while other jobs run on the CPU.
The rail timing uses the native CPU loop at 20.409\,m/s and a 20\,$\mu$s step, with an initial CPU
load of 4.3 on 16 logical CPUs. The 1\,s dynamic cylinder grasp took a median of 0.429\,s over five warmed runs on one CPU core (RTF 2.33), including nodal reconstruction (Appendix~\ref{si:finray-grasp}).

\paragraph*{Cloth, hair\textcolor{black}{,} and marine vehicles}
The cloth and hair CPU runs started on an idle machine. On November 23, 2026, cloth advanced
14.5\,s in \textcolor{black}{1,030}.3\,s using eight threads and a 1\,ms step. Hair advanced 11\,s in 9.12\,s.
For the marine runs, both CPU and GPU were initially idle. With the motor and propeller
models active, the surface vessel advanced 120\,s in 5.05\,s, and the underwater drone with
its tether advanced 154.75\,s in 20.37\,s. Offline BEM and LBM coefficient generation and
rendering of the sea and underwater lighting are excluded.

\subsection{Video Measurements and Metric Reconstruction}
\label{si:video}
We used the original frame times and center detections at the recordings' native resolution. The data comprise 29 observations of tennis-ball rebounds and 15 of ping-pong flight. To convert image distances to millimeters, we used nominal diameters because the specimens were not measured individually. For tennis we used 67\,mm, the midpoint of the ITF Type 1/2 range of 65.4--68.6\,mm~\citep{itf_ball_dimensions_2026}. For ping-pong we used the 40\,mm diameter specified by ITTF Law 2.3.1~\citep{ittf_ball_dimensions_2026}.

We fitted an ellipse to the yellow contour around each detected ball center. To limit the effect of motion blur, we used the minor axis and accepted only frames with a major-to-minor axis ratio of at most 1.15. This left 22 tennis frames and six ping-pong frames for calibration. We varied the HSV saturation threshold from the central value of 60 to 40 and 80, holding the hue and value filters and contour-selection rules fixed.

For the tennis recording, the camera is assumed level and the flight is assumed to stay at nearly
constant depth. Dividing the image's vertical coordinates by the median fitted ball diameter gives
a dimensionless coordinate $\tilde v$. The metric rise is
\begin{equation}
 h_T(t)=D_T[\tilde v_c-\tilde v(t)],
\end{equation}
where $D_T=67$\,mm and the contact reference $\tilde v_c$ comes from an unconstrained quadratic fit to
the first outgoing arc. Neither gravitational acceleration nor the simulated trajectory sets the scale.
Simulation heights are read directly from the ball-center coordinates in the saved time series.

Of the 29 tennis heights, we used the 19 on the first rebound to fit shell stiffness, density, and damping, and withheld \textcolor{black}{the 10 on} the second rebound. Table~\ref{tab:si_metric_results} reports displacement RMSE across both rebounds.

For the ping-pong recording we used a pinhole camera model and assumed that the ball traveled in one vertical plane. The principal point is assumed
to be at the image center, with equal horizontal and vertical image scales and a central vertical field of view of $69^\circ$.
The horizontal goblet rim has a measured minor-to-major axis ratio of $31/88$; its off-axis viewing direction
is included when estimating the camera's downward pitch, $12.1^\circ$.
The ball center $(u,v)$, principal point $(c_x,c_y)$, and focal length $f$ are expressed in pixels. Let $\xi=(u-c_x)/f$ and $\eta=(c_y-v)/f$ be normalized image coordinates, $\theta$ the pitch,
and $A$ the distance parameter of the flight plane. The reconstructed coordinates in millimeters are
\begin{equation}
 Z=\frac{A}{\cos\theta+\eta\sin\theta},\quad
 X=\xi Z,\quad H=(\eta\cos\theta-\sin\theta)Z.
\end{equation}
The nominal ball diameter $D_P=40$\,mm fixes $A$ through the median of
$(d_j/f)/(\cos\theta+\eta_j\sin\theta)$ over the accepted ball outlines, where $d_j$ is the minor-axis length of the fitted ellipse in pixels:
$A=D_P/\operatorname{median}_j[(d_j/f)/(\cos\theta+\eta_j\sin\theta)]$.
Horizontal distance is measured from the cup axis and rise from the ball center in video
frame 128. That blurred detection sets the origin and is excluded from the fit.
Frames 123--127 and 131--137 constrain contact time, two registration offsets, incoming
velocity and spin. The 600-element linear elastic shell has a fixed modulus of 2.3\,GPa and
zero material damping. Differentiating the shell impact and subsequent flight provides the
position sensitivities. First entry is the descending crossing of the nominal water surface
by the ball bottom after clearing the glass. Its time is 0.604\,s on the video clock and
0.599\,s after simulated table contact. The recorded entry time is $0.590\pm0.020$\,s,
where the bound reflects the timing uncertainty in the video. We evaluated the fitted trajectory at the seven withheld positions on descent.

\paragraph*{\textcolor{black}{Pitcher} measurements}
The purifier recording provides four volume readings after water first reaches the \textcolor{black}{pitcher} floor.
At 63.6, 153.2, 240.4\textcolor{black}{,} and 327.6\,s, the observed volumes are approximately 300, 850, \textcolor{black}{1,350}\textcolor{black}{,} and \textcolor{black}{1,700}\,ml.
The corresponding simulated volumes are 328, 789, \textcolor{black}{1,236}\textcolor{black}{,} and \textcolor{black}{1,683}\,ml
(Fig.~\hyperref[fig:validation]{\ref*{fig:validation}b}). The largest absolute difference is 114\,ml, compared with an estimated
visual reading uncertainty of $\pm100$\,ml. First water arrival differs by 75\,ms, within the
approximately 0.2\,s event-reading uncertainty.

Fig.~\hyperref[fig:validation]{\ref*{fig:validation}b} plots the recorded LBM level, averaged over liquid columns away from the jet.
The experimental volumes give levels of 31.6, 89.4, 142.1\textcolor{black}{,} and 178.9\,mm using the model \textcolor{black}{pitcher}'s
110\,mm inner diameter and $h=V/(\pi D^2/4)$. The corresponding LBM levels are 34.7, 83.4, 131.0 and
178.3\,mm, with a largest difference of 11.0\,mm. The $\pm100$\,ml reading bound becomes $\pm10.5$\,mm;
these markers come from volume readings, not separate height measurements from images.

\subsection{Calibration Sensitivity}
\label{si:calibration}

\begin{table*}[t]
\color{reviewblue}
\centering
\small
\tablecaption{\captiontitle{Settings used for the video-calibration sensitivity checks.} We varied the tennis-ball diameter from 65.4 to 68.6\,mm and the vertical field of view in the ping-pong video from $55^\circ$ to $75^\circ$.}
\label{tab:si_metric_settings}
\begin{tabularx}{\textwidth}{@{}l l X@{}}
\toprule
Input & Central choice & Variations \\
\midrule
Tennis-ball diameter & 67\,mm & 65.4, 67.0, 68.6\,mm \\
Ball-contour saturation threshold & 60 & 40, 60, 80 \\
Tennis camera and flight & Level, fixed depth & Not independently calibrated in three dimensions \\
Ping-pong ball diameter & 40\,mm & Nominal size retained \\
Ping-pong vertical field of view & $69^\circ$ & $55^\circ$, $69^\circ$, $75^\circ$ \\
Goblet-rim minor/major ratio & $31/88$ & $29/90$, $31/88$, $33/86$ \\
Displacement-localization allowance & -- & $\pm8.5$\,mm (tennis); $\pm4$\,mm (ping-pong) \\
\bottomrule
\end{tabularx}
\end{table*}

\begin{table*}[t]
\color{reviewblue}
\centering
\tablecaption{\captiontitle{Video reconstruction and calibration sensitivity.} The simulated first rebound peak (863\,mm) fell within the tennis-ball calibration range (782--935\,mm), but the second (457\,mm) exceeded the upper bound by 70\,mm. \textcolor{black}{The ranges reflect sensitivity to calibration assumptions.}}
\label{tab:si_metric_results}
\begin{tabularx}{\textwidth}{@{}X r r r@{}}
\toprule
Quantity & Central result (mm) & Calibration range (mm) & Simulation (mm) \\
\midrule
Tennis, first rebound peak & 856 & 782--935 & 863 \\
Tennis, second rebound peak & 349 & 314--387 & 457 \\
Ping-pong, peak rise & 473 & 420--540 & 488 \\
\midrule
Tennis displacement RMSE (both rebounds) & 68 & 65--89 & -- \\
Ping-pong horizontal RMSE (withheld) & 1.6 & 1.1--18.7 & -- \\
Ping-pong vertical RMSE (withheld) & 31.2 & 19.2--69.3 & -- \\
\bottomrule
\end{tabularx}
\end{table*}

Table~\ref{tab:si_metric_settings} lists the variations evaluated around the central reconstruction. All values in Table~\ref{tab:si_metric_results} are in millimeters.
Changing the assumed diameter or camera geometry shifts an entire reconstructed trajectory. The ranges therefore quantify sensitivity to shared calibration assumptions and should not be read as statistical confidence intervals for individual observations.
A displacement-localization allowance of $\pm8.5$\,mm for tennis and $\pm4$\,mm for ping-pong is included
in the reported peak-rise ranges. The \hyperref[tab:si_metric_results]{RMSE ranges} below vary only the diameter/geometry parameters.

The tennis simulation's second rebound remains above the estimated peak range in these checks.
The ping-pong estimates depend on the assumed camera intrinsics, horizontal circular rim and vertical
flight plane. These checks do not bound unknown motion outside that plane, lens distortion or departures
of the actual ball from its nominal size. The frame-based event-time comparisons and the water-volume
comparison are unchanged by the length calibration.

\begingroup
\color{reviewcyan}
\subsection{Elastic and Plastic Response in Comparison with NeDO}
\label{si:nedo-buckling}
\begin{figure*}[!t]
\centering
\includegraphics[width=\textwidth]{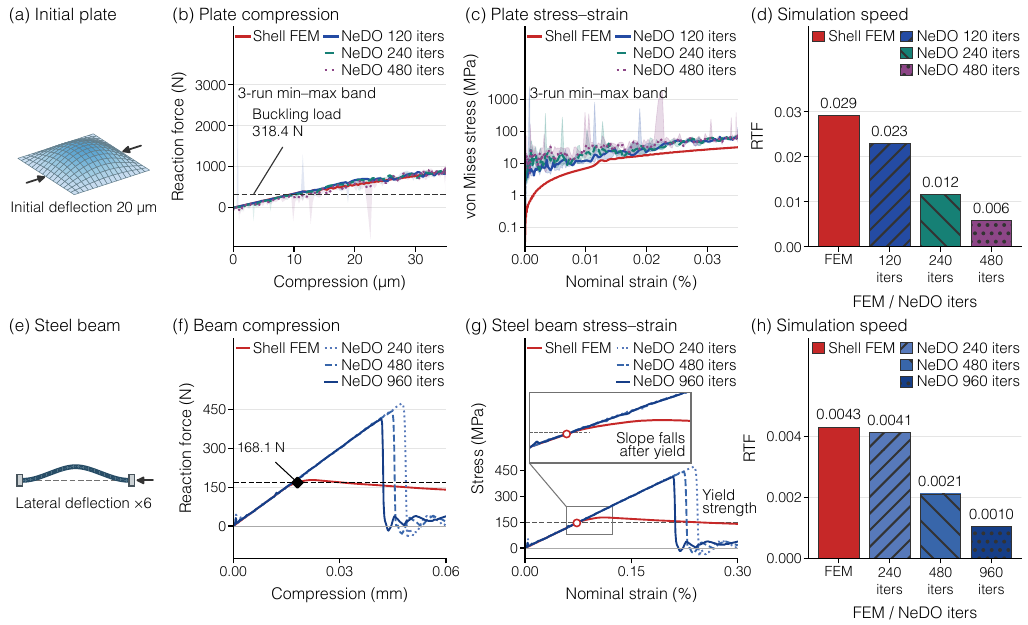}
\setlength{\abovecaptionskip}{3pt}
\color{reviewcyan}
\caption{\captiontitle{Elastic and plastic response under compression.}
(a--d) Both plate solvers start from the same deflected shape, shown with its transverse displacement magnified 1,000-fold. Curves in (b,c) show pointwise medians with the range of three runs shaded. The horizontal line marks the 318.4\,N ideal flat-plate buckling load. Panel (c) plots the maximum recovered von Mises stress on either plate face against nominal compressive strain, calculated from the end displacement and the initial plate length (logarithmic stress axis). The GPU \textcolor{black}{RTFs} cover the complete 160\,ms compression.
(e--h) Steel beam at 0.060\,mm grip shortening, with transverse displacement magnified sixfold. The diamond marks the analytical tangent-modulus buckling load. Nominal stress is the reaction force divided by the initial area. Panel (g) shows the full stress--strain curves. The inset enlarges the boxed yield region. At first local FEM yield (circle, 146.5\,MPa nominal stress), the FEM curve begins to lose slope while the NeDO curves remain nearly linear through this region. Panel (h) reports the RTF for the full 80\,ms compression, computed as 0.080\,s divided by the measured runtime.
}
\label{fig:nedo-buckling}
\end{figure*}

We initialized both dynamic solvers with the same deflected aluminum plate (100 by 100 by 0.5\,mm) at rest. On the $32\times32$ grid, the prescribed transverse deflection was $w_0=A\sin(\pi x/L)\sin(\pi y/L)$, with $A=20\,\mu$m and $L=100$\,mm. Both models used a flat stress-free reference. The initial deflection was elastic and was released as end shortening began. Boundary nodes followed the same in-plane motion in both solvers, with zero transverse edge displacement. The plate shortened by 35\,$\mu$m over 160\,ms. We split each quadrilateral into two triangles for NeDO and used the released weights and physical energy~\citep{zhou2026nedo}, with hinge stiffness set by independent cylindrical bending.

\begin{figure*}[!t]
\centering
\includegraphics[width=\textwidth]{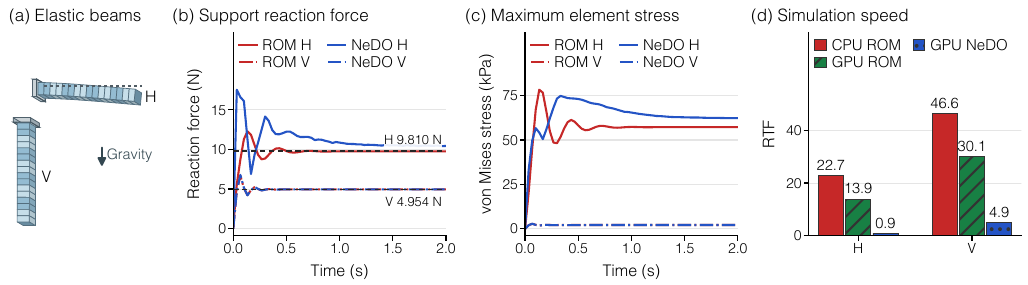}
\setlength{\abovecaptionskip}{3pt}
\color{reviewcyan}
\caption{\captiontitle{Additional comparisons for gravity-loaded elastic beams.} (a--d) Horizontal (H) and vertical (V) gravity-loaded beams. Panel (a) shows both final ROM shapes at the same scale, with their fixed supports. The dashed edge marks the unloaded horizontal beam. The dashed lines in (b) mark the static support reaction forces $mg$ (9.810\,N for H and 4.954\,N for V). Panel (c) shows the maximum von Mises stress over all tetrahedra at each saved time. The RTF covers 2\,s of motion.}
\label{fig:nedo-elastic-beams}
\end{figure*}

Fig.~\ref{fig:nedo-buckling}(a--d) shows three runs each at 120, 240\textcolor{black}{,} and 480 NeDO iterations per step, an initial update scale of 0.1\,$\mu$m and a 125\,$\mu$s time step. Across all nine 120-versus-240 run pairs, the reaction curves differed by 45.8 to 281.8\,N RMS and final shapes by 0.022 to 0.412\,mm RMS over the nodes. Halving the time step at 120 iterations changed the final shape by 0.034 to 0.394\,mm RMS relative to the three original runs. We could not establish convergence of both reaction and shape at 120 iterations. For (c), we used the same thin-shell stress recovery on all saved shapes. We offset the midsurface by half the thickness along its normals, evaluated both in-plane principal stretches on each surface triangle, and applied the elastic plane-stress law. At each shortening we took the maximum von Mises stress across both faces. At full shortening this gave 31.7\,MPa for the FEM, compared with 33.1\,MPa extrapolated from its through-thickness stresses. NeDO values are elastic estimates from geometry, including transient peaks, and do not establish a material failure stress. Median GPU RTFs were 0.0292 for the explicit shell FEM and 0.0230, 0.0116, 0.0058 for the three NeDO budgets, respectively. These timings include reaction and shape readouts every millisecond and exclude initialization. They quantify cost at the stated settings. Doubling the loading duration to 320\,ms also reversed the FEM buckling direction (center deflection -0.686 versus 0.685\,mm), so the sign of the final deflection alone cannot establish accuracy.

We next prescribed the same 0.060\,mm shortening over 80\,ms to a clamped steel beam in both models (Fig.~\ref{fig:nedo-buckling}(e--h)). Our shell FEM models yielding through the thickness. For this test we coupled the released NeDO optimizer to a local plastic hinge law with an elastic membrane. In the FEM, local yielding began at a nominal compressive stress of 146.5\,MPa and the stress--strain slope decreased. The hinge curves retained nearly their initial slope through this range. With an initial update scale of 0.1\,$\mu$m, increasing the iterations per step from 240 to 480 to 960 shifted the peak reaction from 473.5 to 443.5 to 414.4\,N. The force drop did not converge over this sweep. With both grips stationary, the RMS reaction was 0.87\,N at 960 iterations. Under compression, the 480- and 960-iteration curves differed by 2.4\,N RMS through 0.040\,mm shortening and by 167.6\,N RMS thereafter. The recorded GPU times include stepping and state and reaction readout, with initialization excluded.

\paragraph*{Additional elastic-beam comparisons}

We additionally tested a modified horizontal beam and the original vertical beam from the NeDO examples (Fig.~\ref{fig:nedo-elastic-beams}(a--d)). Each comparison used the same tetrahedral mesh, material law, gravity\textcolor{black}{,} and time step for NeDO and ROM. A separate run at 9.0\,m/s$^2$ supplied the 12-mode basis for each beam, and both were tested at 9.81\,m/s$^2$. For the horizontal beam we raised both Young's moduli by a factor of 200, to 2 and 200\,MPa, keeping the geometry and weight fixed. With 120 NeDO iterations per step, the 400\,mm beam deflected 31.7\,mm at its tip after 2\,s. The ROM predicted 28.9\,mm. The displacement histories differed by 22.0\% in relative $L_2$ norm. For the vertical beam the corresponding difference was 2.3\%. NeDO and ROM each gave 4.96\,mm of tip extension at 2\,s, compared with 4.99\,mm from the one-dimensional static solution obtained by integrating the uniaxial stretch under self-weight across the eight density bands. The static vertical support reactions equal the weights of the beams. We recovered the simulated reactions and Cauchy stresses using all 384 tetrahedra at each saved time. ROM timings exclude basis construction and use one Ryzen 7 9700X thread or an RTX 5070 Ti GPU. We measured NeDO runtime on the same GPU using the timer in its official implementation.
\par
\endgroup

\FloatBarrier

\subsection{Reference Calculations for Theoretical Validation}
\label{si:theory}

\paragraph*{Sandwich beam}
The layered cantilevers are compared with sandwich beam theory including core shear and the face sheets'
own bending stiffness~\citep{allen1969sandwich}. Fig.~\ref{fig:si_beam_mesh} shows the displacement error at three mesh resolutions for each span.
For the finest meshes, the 150, 250\textcolor{black}{,} and 500\,mm beams have tip deflections of 0.4877, 1.2453\textcolor{black}{,} and 6.5141\,mm,
against theoretical values of 0.4895, 1.2514\textcolor{black}{,} and 6.5404\,mm. All three differences are below 0.5\,\%.
In the corresponding thin-face estimates, core shear accounts for approximately 71, 47\textcolor{black}{,} and 18\,\% of total
deflection. The comparison therefore covers both shear-dominated and bending-dominated responses.

\begin{figure}[!t]
\color{reviewblue}
\centering
\includegraphics[width=\columnwidth]{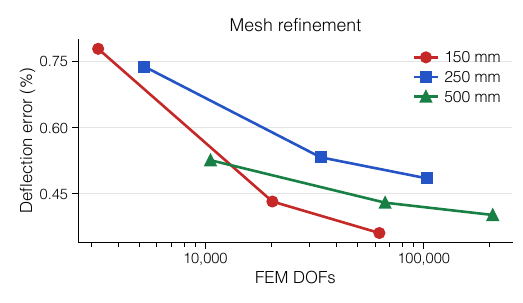}
\caption{\captiontitle{Sandwich-beam tip-deflection error against theory.} Circles, squares\textcolor{black}{,} and triangles indicate spans of 150, 250\textcolor{black}{,} and 500\,mm, respectively.}
\label{fig:si_beam_mesh}
\end{figure}

A separate fine-mesh stress calculation for the 250\,mm beam compares the width-averaged through-thickness
von Mises profile near mid-span with the theoretical profile. Maximum relative differences are below
0.007\,\% in both the faces and core. This local comparison excludes the clamped and loaded end regions.
Together, the displacement and stress checks test the full FEM model when material stiffnesses differ greatly;
they do not depend on a structural ROM.

\paragraph*{Undamped release of the 250\,mm beam}
We removed the uniform 100\,N end load from the static equilibrium state at zero velocity. The dynamic mesh used 264 H20 elements and \textcolor{black}{5,148} free coordinates. We assumed densities of \textcolor{black}{2,700} and 100\,kg/m$^3$ for the aluminum faces and foam core, respectively. Full FEM used a consistent mass matrix. Each ROM retained the lowest-frequency modes of the same clamped mesh and projected the initial displacement onto them. Both used the constant-average-acceleration Newmark scheme.

Table~\ref{tab:beam-release} compares the tip displacement averaged over end nodes and the width-averaged shear stress $\tau_{xz}$ at mid-span and mid-core. We divide the RMS difference over one second by the RMS of the full-FEM history. The second mode received negligible energy from this load. Eight modes brought the tip error below 1\%, but the shear stress error remained 15.84\%. The stress comparison depends on the reference discretization. Over the first 10\,ms, halving the full-FEM time step changed its stress history by 14.17\% in relative RMS.

The independent Timoshenko model includes core shear and rotary inertia. We computed its section properties from the same layers, solved the clamped-free frequency equation, and summed 256 modes. We recovered mid-core shear stress from the section shear force using the layered beam's shear profile. Tip displacement errors relative to full FEM rose from 5.50\% over the first cycle to 142.82\% over one second as the phases diverged. These are waveform errors at matched times.

\begin{table}[t]
\color{reviewblue}
\centering
\tablecaption{\captiontitle{Undamped sandwich-beam release.} The 64-mode model ran at 9.32 times real time. Relative RMS errors were 0.117\% for tip displacement and 5.29\% for core shear stress. \textcolor{black}{Errors are relative to full FEM over the first second after release.}}
\label{tab:beam-release}
\footnotesize
\setlength{\tabcolsep}{3pt}
\begin{tabularx}{\columnwidth}{>{\raggedright\arraybackslash}Xrrr}
\toprule
Model & RTF & Tip error (\%) & Shear error (\%) \\
\midrule
Full FEM & 0.0115 & --- & --- \\
1 mode & 9.92 & 8.48 & 31.44 \\
2 modes & 9.67 & 8.48 & 31.44 \\
4 modes & 9.68 & 2.45 & 27.94 \\
8 modes & 9.62 & 0.846 & 15.84 \\
16 modes & 9.47 & 0.357 & 8.98 \\
32 modes & 9.43 & 0.179 & 6.17 \\
\rowcolor{tablehighlight}
64 modes & 9.32 & 0.117 & 5.29 \\
Beam theory (256 terms) & 8.16 & 142.82 & 141.77 \\
\bottomrule
\end{tabularx}
\end{table}

\paragraph*{Tank drainage and jet velocity}
The draining-tank benchmark compares the falling jet with the Bernoulli velocity
$v_{\mathrm{ideal}}=\sqrt{2g(H-z)}$, where $H-z$ is the head above the measurement plane.
The comparison includes the jet's travel time when matching velocity to the falling tank level.
For heads of 60--220\,mm after the first 0.3\,s, the mean velocity ratio on the 5\,mm grid was
$C_v=v_{\mathrm{jet}}/v_{\mathrm{ideal}}=1.018$ (Fig.~\hyperref[fig:theoreticalvalidation]{\ref*{fig:theoreticalvalidation}c}).
The total liquid mass changed by $4.49\times10^{-6}$ of its initial value.

Torricelli drainage predicts
\begin{equation}
 \frac{\mathrm{d}\sqrt h}{\mathrm{d}t}=-\frac{a}{A}C_d\sqrt{\frac{g}{2}},
\end{equation}
with tank area $A$, orifice area $a$ and discharge coefficient $C_d$.
The simulated $\sqrt h$ decreased nearly linearly ($R^2=0.99978$). Using the mean $C_d=0.997$
measured from this run, the maximum water-level difference was 2.70\,mm
(Fig.~\hyperref[fig:theoreticalvalidation]{\ref*{fig:theoreticalvalidation}b}). This tests the time dependence of drainage using the
simulated discharge coefficient. The coefficient exceeds the value of about 0.6 typical of a
sharp-edged thin plate~\citep{lienhard1984velocity}.

\paragraph*{Ball flight under gravity and in orbit}
For the paddle task (Section~\ref{sec:review-space}), the vacuum return time at launch height is $T=2\sqrt{2h/g}$. At $h=0.30$\,m it is 0.49462, 0.80430\textcolor{black}{,} and 1.21716\,s on Earth, Mars\textcolor{black}{,} and the Moon. After the first two intervals, mean simulated airtimes are 0.50004, 0.80439\textcolor{black}{,} and 1.21715\,s (21, 12\textcolor{black}{,} and seven intervals, standard deviations 0.00021, 0.00003\textcolor{black}{,} and 0.00002\,s). The respective differences of $+1.10$\,\%, $+0.010$\,\%\textcolor{black}{,} and $-0.0012$\,\% include paddle control and any aerodynamic loads (Fig.~\hyperref[fig:theoreticalvalidation]{\ref*{fig:theoreticalvalidation}d}).

In orbit, gravity and gas density vanish. From the first saved state, $\mathbf r(t)=\mathbf r_0+\mathbf v_0(t-t_0)$ predicts the next positions without fitting. Across 15 states at 0.267--0.500\,s, the largest 3D error is $5.73\times10^{-8}$\,m, including single-precision quantization. The interval lies between paddle and wall contact (0.250 and 0.506\,s), so this tests free flight (Fig.~\hyperref[fig:theoreticalvalidation]{\ref*{fig:theoreticalvalidation}e}).

\paragraph*{Rail-vehicle frequency response}
A passenger vehicle crosses dipped rail joints spaced 25\,m apart. The floating-base multibody model contains
a flexible car body, two rigid bogies and four rigid wheelsets, with primary and secondary suspensions, Hertz wheel--rail contact,
and equivalent track masses on springs and dampers. Vehicle masses, geometry\textcolor{black}{,} and spring stiffnesses follow
\citet{demir2016suspension}; the rail profile and track parameters follow \citet{mandal2016dipped}.
The 33.5\,m car body is a windowed box discretized with \textcolor{black}{5,948} linearized quadrilateral shell elements
(\textcolor{black}{6,160} nodes, \textcolor{black}{36,960} DOF). An equivalent wall represents the framed structure: its membrane stiffness is
tuned to a 10\,Hz first free-free vertical bending mode, with assumed panel and bolster bending stiffnesses
of 5 and 100\,MN\,m. Added floor and roof masses match the 48.2\,t body mass, center-of-mass height and
pitch inertia. These structural assumptions do not make this a measured car-body model.

Three vertical bending modes at 10.00, 21.01\textcolor{black}{,} and 28.74\,Hz and two static correction vectors reduce the
elastic response to five coordinates, with assumed 2\,\% modal damping. The six rigid modes are represented
by the floating frame; elastic modes are mass-orthogonal to it, neglecting second-order deformation terms
in the inertia. Secondary suspension forces depend on the relative motion between each bogie and its
deforming floor attachment and return equal generalized loads to the elastic coordinates.
Suspension dampers retain their rigid-body sizing for bounce and bogie-pitch damping ratios of 0.15 and 0.30;
the flexible system's bounce ratio is 0.146. Constant-speed runs examine vertical translation, pitch and
elastic bending through the same floating-base dynamics used for the robotic examples.

For 64 speeds from 4 to 70\,m/s, an independent planar linearization about static equilibrium gives the periodic reference. Its matrices include five elastic coordinates, suspension coupling, preloaded Hertz contact\textcolor{black}{,} and equivalent track response. At each rail-input harmonic we solve
\begin{equation}
 (K-\omega^2 M+\mathrm{i}\omega C)\widehat q=\widehat f,
\end{equation}
with the arrival delay of each wheelset. We sum the harmonics and compare vertical, pitch\textcolor{black}{,} and mid-car elastic amplitudes with half the settled peak-to-peak values from the nonlinear simulation (Fig.~\hyperref[fig:theoreticalvalidation]{\ref*{fig:theoreticalvalidation}f,g}).

Bounce and coupled bending frequencies are 0.920 and 9.90\,Hz. Above 20\,\% of each reference peak, maximum relative errors in vertical motion, pitch\textcolor{black}{,} and bending are 0.26, 0.34\textcolor{black}{,} and 3.94\,\%. Across all speeds, maximum absolute errors are $8.43\times10^{-8}$\,m, $1.01\times10^{-8}$\,rad and $1.37\times10^{-7}$\,m. Peak sampled bending (15.2\,$\mu$m at 20.409\,m/s) occurs near the 12th joint-passing harmonic with wheel contact maintained.

At 60.159\,m/s, reducing the step from 20 to 5\,$\mu$s \textcolor{black}{changed} bending error from $-3.94$ to $-1.89$\,\%. Nonlinear Hertz contact also \textcolor{black}{contributed}. Separately, the five-coordinate ROM \textcolor{black}{reproduced} full-FEM static attachment displacement to numerical precision. Under undamped in-phase and anti-phase loads at 0.93--15\,Hz, attachment compliance and mid-car response \textcolor{black}{differed} by at most 0.12 and 0.48\,\%. These checks distinguish structural reduction error from time integration and linearization error for the assumed vehicle.

\par\endgroup
\end{document}